\documentclass{article}

\usepackage{PRIMEarxiv}

\usepackage[utf8]{inputenc} % allow utf-8 input
\usepackage[T1]{fontenc}    % use 8-bit T1 fonts
\usepackage{hyperref}       % hyperlinks
\usepackage{url}            % simple URL typesetting
\usepackage{booktabs}       % professional-quality tables
\usepackage{amsfonts}       % blackboard math symbols
\usepackage{nicefrac}       % compact symbols for 1/2, etc.
\usepackage{microtype}      % microtypography
\usepackage{lipsum}
\usepackage{fancyhdr}       % header
\usepackage{graphicx}       % graphics
\graphicspath{{media/}}     % organize your images and other figures under media/ folder
\usepackage{amsmath}
\usepackage{mathtools}
\usepackage{algorithm}
\usepackage{algpseudocode}
\usepackage{xcolor}

\title{
Evolutionary In-Context Learning for Classification with Large Language Models

}

\author{
 Mar{\'\i}a Pe{\~n}asco \\
  Faculty of Informatics\\
  University of Murcia, Spain\\
  \texttt{maria.p.g2@um.es} \\
   \And
 Fernando Jiménez \\
  Dept. Information and Communications Engineering\\
  University of Murcia, Spain \\
  \texttt{fernan@um.es} \\
}

\begin{document}
\maketitle

\begin{abstract}
Large language models (LLMs) offer an alternative approach to supervised classification through in-context learning, without requiring parameter fine-tuning. However, their predictive performance depends heavily on how the classification task is formulated and which labeled examples are provided as demonstrations. In this paper, we propose an evolutionary in-context learning framework that jointly optimizes natural language classification instructions and the selection of few-shot demonstrations. The proposed approach employs a hybrid evolutionary representation combining textual instructions and a binary vector encoding the selected demonstrations. LLM-driven semantic variation operators evolve the classification instructions, while conventional binary variation operators evolve the subset of labeled examples. To mitigate the computational cost of repeated LLM inference during the evolutionary search, fitness caching and batch classification are incorporated. Two recovery strategies are also introduced to handle invalid LLM responses. The proposed framework is evaluated on tabular classification problems using nested cross-validation and compared with seven conventional machine learning classifiers. The experimental results reveal both the potential and the current limitations of the approach, achieving competitive predictive performance in some experimental settings while remaining inferior to conventional classifiers in others. Beyond these empirical findings, this work represents a first step towards the development of evolutionary in-context learning methodologies, in which adaptation to a specific prediction task is achieved by optimizing the contextual information supplied to an LLM rather than modifying its internal parameters.
\end{abstract}

% keywords can be removed

\section{Introduction}
Supervised classification is one of the fundamental tasks in machine learning. Given a set of labeled observations described by a collection of input attributes, the objective is to learn a mapping capable of assigning previously unseen instances to one of a predefined set of classes. A particularly relevant setting is tabular classification, where observations are represented as rows and attributes as columns, typically combining numerical and categorical information. Tabular data arise naturally in a wide range of real-world domains, including medicine, finance, industry, bioinformatics education and environmental sciences. Consequently, a broad range of machine learning techniques have been developed and successfully applied to this type of problem. These include models with substantially different learning principles, such as decision trees, random forests, support vector machines (SVMs), multilayer perceptrons (MLPs), k-nearest neighbors (kNN) and gradient-boosting approaches such as XGBoost. Despite the remarkable progress achieved by these methods, their effectiveness depends on the characteristics of the data, the selection of appropriate hyperparameters and the learning biases associated with each particular model.

In parallel, Evolutionary Computation (EC) has become an established paradigm for search, optimization and machine learning. Evolutionary algorithms explore complex search spaces through population-based processes inspired by natural evolution, typically combining selection mechanisms with variation operators such as crossover and mutation. Their flexibility, derivative-free nature and ability to handle discrete, continuous, mixed, constrained and multi-objective search spaces have made them particularly suitable for problems in which conventional optimization techniques are difficult to apply. Within machine learning, evolutionary methods have been extensively employed for tasks such as feature selection, hyperparameter optimization, model and architecture design, ensemble construction, rule learning and automated machine learning.

More recently, the emergence of LLMs has introduced a new paradigm into Artificial Intelligence. Models trained on massive corpora have demonstrated capabilities that extend considerably beyond conventional natural-language processing, including reasoning, code generation, information extraction, decision support and the execution of tasks from natural-language instructions. Particularly relevant is their ability to adapt their behavior through prompting and in-context learning (ICL), where task instructions and labeled examples can be included in the model context without modifying its parameters. This capability has stimulated increasing interest in applying LLMs to structured and tabular prediction tasks. Previous research has shown that tabular observations can be serialized into textual representations and processed by LLMs for zero-shot and few-shot classification, while recent tabular foundation models further demonstrate the potential of in-context learning for tabular prediction. Nevertheless, the performance of an LLM-based classifier can depend strongly on how the task is formulated and on which labeled examples are supplied as demonstrations.

These developments have also motivated a rapidly growing interaction between LLMs and EC. The two paradigms offer complementary capabilities: evolutionary algorithms provide robust population-based exploration, whereas LLMs provide a generative mechanism capable of manipulating semantically meaningful objects expressed in natural language or source code. Recent research has therefore explored their integration for applications including automatic prompt optimization, automated code generation, algorithm and heuristic design, hyperparameter and architecture search and optimization itself. In the opposite direction, LLMs can participate directly in evolutionary processes as generators, variation operators, surrogate reasoning mechanisms, or components for designing and adapting optimization algorithms. This bidirectional relationship is giving rise to a new family of hybrid LLM-EC systems in which semantic generation and evolutionary search interact iteratively.

This work investigates this interaction in the context of supervised classification and proposes an LLM-based evolutionary framework for supervised classification with tabular data. Instead of training or fine-tuning the LLM parameters, the proposed approach treats the LLM as a fixed classifier operating through in-context learning. The central hypothesis is that the behavior of such a classifier can be improved by evolutionary search over the information supplied in its context. To this end, each evolutionary individual jointly represents two complementary components: a textual instruction, defining how the LLM should perform the classification task and a subset of labeled training instances to be included as demonstrations. The resulting representation can be expressed as

$$ 
\mathbf{X}=(P,\mathbf{B})
$$

Evolution therefore operates simultaneously at two different levels. On the one hand, the algorithm searches the space of natural-language instructions through LLM-based semantic crossover and mutation operators. On the other hand, conventional binary evolutionary operators search the combinatorial space of labeled demonstrations. The fitness of an individual is determined by the predictive performance obtained when the resulting prompt and selected demonstrations are used by the LLM to classify validation instances. In this way, the LLM plays a dual role within the framework: it acts both as the predictive model whose behavior is optimized and as a generative mechanism supporting the evolutionary manipulation of textual instructions.

A relevant characteristic of the proposed framework is its general-purpose formulation. The evolutionary representation and search process are not intrinsically tied to a particular tabular dataset or to a specific set of attributes or classes. Dataset instances are serialized into a generic textual representation, while the classification labels and demonstrations are incorporated dynamically into the LLM context. Similarly, the evolutionary framework is conceptually independent of a particular LLM or inference provider, allowing different underlying models to be incorporated without modifying the fundamental optimization procedure.

The main contributions of this work can be summarized as follows:

\begin{enumerate}

\item A general evolutionary framework is proposed for performing supervised
classification of tabular data through a fixed pretrained LLM and in-context
learning, without requiring model fine-tuning.

\item A mixed evolutionary representation $\mathbf{X}=(P,\mathbf{B})$ is
introduced to jointly optimize the classification instruction and the
subset of labeled demonstrations supplied to the LLM. This enables
evolutionary search to determine both how the classification problem is
presented to the model and which examples are most useful for supporting its
predictions. Candidate solutions are compared using a lexicographic
criterion in which predictive accuracy is the primary objective and the
number of selected demonstrations is minimized only when predictive
performance is identical. This promotes parsimonious in-context configurations
without trading predictive performance for prompt compactness.

\item LLM-based semantic crossover and mutation operators are incorporated to
evolve textual instructions, while conventional binary evolutionary operators
are employed to evolve the demonstration subset. The LLM consequently
participates both in classification and in the evolutionary search process
itself.

\item Computational mechanisms are incorporated to make the repeated use of
LLM inference within evolutionary optimization more practical. In particular,
batching allows multiple validation instances associated with the same
evolutionary individual to be classified within a reduced number of LLM
requests, avoiding unnecessary repetition of common prompt information. In
addition, a fitness cache stores previously evaluated $\mathbf{X}=(P,\mathbf{B})$ 
configurations so that duplicated individuals can reuse an existing evaluation
rather than triggering additional LLM inference. Importantly, the cache avoids
redundant evaluations without requiring duplicate individuals to be removed
from the evolutionary population.

\item A controlled inference strategy is introduced to improve
evaluation consistency and experimental reproducibility while
preserving the stochasticity required by evolutionary search. Fitness
evaluation uses deterministic inference settings and a fixed seed, whereas
LLM-based crossover and mutation use independently generated seeds to promote
semantic diversity. These variation seeds are generated from the
experiment-level pseudorandom number generator, allowing the sequence of LLM
requests to be reproduced when the global experimental seed is fixed. This
strategy provides controlled stochasticity throughout the evolutionary process,
subject to the best-effort reproducibility guarantees provided by the
underlying LLM inference system.

\item A rigorous outer cross-validation protocol is adopted to obtain an
unbiased estimate of predictive performance. All methods share exactly the
same stratified outer test folds, which remain completely isolated from
optimization and model-selection decisions. Within each outer training set,
the proposed framework uses mutually disjoint demonstration and fitness
subsets for evolutionary optimization, whereas conventional classifiers use
an inner stratified cross-validation procedure for hyperparameter selection.
This design prevents information from the outer test folds from influencing
either evolutionary search or conventional model selection and provides a
common basis for performance comparison.

\end{enumerate}

The proposed framework is evaluated on tabular classification and compared against consolidated machine learning classifiers representing different learning paradigms, including decision trees, random forests, SVMs, MLPs, kNN and XGBoost. Besides predictive accuracy, computational runtime is considered explicitly because repeated LLM inference constitutes an important practical aspect of evolutionary LLM-based methods. The experimental design therefore aims not only to assess whether evolutionary optimization of prompts and demonstrations can produce competitive classifiers, but also to characterize the computational implications of the proposed approach and the benefits provided by batching and caching.

The remainder of this paper is organized as follows. \hyperref[sec:soa]{\textbf{Section 2}} reviews the state of the art, with particular attention to recent research at the intersection of LLMs, evolutionary and genetic computation and machine learning classification. \hyperref[sec:framework]{\textbf{Section 3}} introduces the proposed LLM-based evolutionary framework for classification. It first formulates the optimization problem and discusses the advantages and distinctive characteristics of the LLM-based approach with respect to conventional classification approaches. The evolutionary algorithm is then described in detail, including its representation, population initialization, fitness function and its batching and caching mechanisms, mating selection, variation operators, survival selection and algorithmic parameters. \hyperref[sec:results]{\textbf{Section 4}} presents the initial experimental study, results and discussion across Iris and Seeds. It describes the datasets and comparison algorithms, followed by the experimental methodology based on nested cross-validation and inner-loop hyperparameter optimization, reporting predictive accuracy, runtime and demonstration counts. \hyperref[sec:improving_generalization]{\textbf{Section 5}} investigates strategies for improving out-of-sample generalization on local models, including demonstration limits, fitness regularization and class coverage repair. \hyperref[sec:statistical_discussion]{\textbf{Section 6}} conducts a rigorous statistical comparison against conventional classifiers using the Nadeau-Bengio corrected $t$-test with Holm adjustment and summarizes the resulting rankings. Finally, \hyperref[sec:conclusion]{\textbf{Section 7}} summarizes the main conclusions of the study and outlines directions for future research.

\section{State of the art}
\label{sec:soa}

This section reviews recent work at the intersection of LLMs, evolutionary and genetic computation and machine learning classification. The review was conducted using LLM, evolutionary, genetic, machine learning, classifier and classification as the main search terms. The literature is organized into four blocks, moving from the use of LLMs for tabular classification and few-shot learning \hyperref[sub_sec:soa1]{\textbf{(Section 2.1)}}, through automatic optimization of prompts and examples \hyperref[sub_sec:soa2]{\textbf{(Section 2.2})}, to the evolutionary optimization of prompts through LLMs \hyperref[sub_sec:soa3]{\textbf{(Section 2.3})} and finally to work that combines LLMs and evolutionary search specifically for tabular learning tasks \hyperref[sub_sec:soa4]{\textbf{(Section 2.4})}. Finally, \hyperref[sub_sec:soa5]{\textbf{Section 2.5}} provides a synthesis of the preceding subsections and concludes with the formalization of the problem.

\subsection{LLMs for tabular classification and few-shot learning}
\label{sub_sec:soa1}

Hegselmann et al. \cite{hegselmann2023tabllm} introduced TabLLM, a method that serializes tabular rows into natural-language strings and feeds them, together with a short task description, to a large language model for zero-shot and few-shot classification. Several serialization strategies are compared, including manual templates, table-to-text models and LLM-generated descriptions. Despite its simplicity, TabLLM is shown to outperform prior deep-learning-based tabular classifiers on several benchmarks and to remain competitive with strong baselines such as gradient-boosted trees, particularly when only a handful of labeled examples are available. This result establishes that pretrained LLMs already encode useful prior knowledge for tabular prediction and that even a small number of demonstrations can substantially shape their behavior.

A closely related question is which demonstrations should be chosen when only a limited annotation budget is available. Su et al. \cite{su2023selective} address this through the concept of selective annotation, formulating a two-step framework in which a small, representative pool of examples is first selected from unlabeled data and later retrieved per test instance to build the prompt. Their graph-based method, vote-$k$, consistently improves task performance over random selection across a wide range of natural language tasks, achieving performance close to that of supervised fine-tuning while requiring far less annotation effort. Taken together, these two works establish the starting point of this work: LLMs are capable predictors for tabular data through in-context learning and the specific examples supplied as context have a decisive effect on their performance, which motivates treating example selection as an optimization problem in its own right.

\subsection{Automatic optimization of prompts and exemplars}
\label{sub_sec:soa2}

Building on the observation that prompt design strongly influences LLM behavior, several works have proposed automating this design process instead of relying on manual prompt engineering. Xu et al. \cite{xu2022gps} propose GPS, which applies a genetic algorithm (GA) to search for effective natural-language prompts using only a small validation set and no parameter updates. GPS is shown to outperform manually written prompts by a considerable margin and to be competitive with parameter-efficient tuning methods, demonstrating that discrete, gradient-free evolutionary search is a viable approach for prompt optimization.

Most automatic prompt optimization (APO) approaches, however, have historically focused either on optimizing the instruction text or on selecting exemplars, but rarely on both jointly. Wan et al. \cite{wan2024teach} provide a systematic comparison between instruction optimization (IO) and exemplar selection (ES) techniques, both in isolation and in combination, across a diverse set of tasks. Their findings indicate that reusing model-generated input-output pairs as exemplars consistently improves performance over instruction-only methods and that exemplar selection strategies as simple as random search can outperform more elaborate instruction optimization methods. They further report a synergistic effect when instructions and exemplars are optimized together, with combined approaches surpassing either component alone. This finding is nuanced by Cegin et al. \cite{cegin2025random}, who investigate few-shot selection strategies for LLM-based text augmentation and find that, contrary to intuition, more informed exemplar selection heuristics yield only marginal and inconsistent gains over random selection. Their conclusion is that, unless more robust selection strategies are developed, random sampling of demonstrations remains a reasonably strong default. Together, this block of work introduces the problem addressed in this study: instructions and exemplars are complementary components of a prompt, their joint optimization can outperform optimizing either one alone, yet effective and robust example-selection strategies are still an open question.

\subsection{Evolutionary optimization of prompts through LLMs}
\label{sub_sec:soa3}

A further step in this line of research replaces conventional evolutionary operators, which manipulate text through heuristic or syntactic transformations, with the LLM itself acting as the source of variation. Guo et al. \cite{guo2024evoprompt} propose EvoPrompt, a framework that connects LLMs with evolutionary algorithms so that new candidate prompts are generated by the LLM according to evolutionary operators, while a development set guides selection across generations. Starting from an initial population of prompts and requiring no gradients, EvoPrompt is reported to significantly outperform both human-engineered prompts and prior automatic prompt generation methods on a large collection of language understanding, generation and reasoning benchmarks, for both closed- and open-source models.

Fernando et al. \cite{fernando2024promptbreeder} take this idea further with Promptbreeder, a self-referential mechanism in which the LLM not only mutates a population of task-prompts but also evolves the mutation-prompts that govern how mutation is performed. This self-referential design allows the system to adapt its own search operators over the course of evolution. Promptbreeder is shown to outperform established prompting strategies such as Chain-of-Thought and Plan-and-Solve on arithmetic and commonsense reasoning benchmarks and to scale to more intricate tasks such as hate speech classification. More recently, Loss and Dhuvad \cite{lossdhuvad2025llmga} present a GA in which textual individuals are manipulated by LLM-guided genetic operators and an LLM is additionally used to judge the correctness of candidate outputs, forming the basis of the fitness function. Their experiments across several public datasets and multiple modern LLMs show that GA-driven prompt engineering can consistently produce solutions that are both more accurate and more efficient than prompts written by engineers with domain knowledge but without a full understanding of model-specific prompting idiosyncrasies. This block of work therefore establishes the core mechanism adopted in this study: LLMs can act as semantic crossover and mutation operators within an evolutionary loop, driving the search over natural-language instructions far beyond what conventional syntactic operators allow.

\subsection{Application of LLM and evolutionary search to tabular learning}
\label{sub_sec:soa4}

Closer to the setting of this study, some recent contributions have started to address the practical and methodological challenges of running evolutionary prompt search efficiently, or have applied the combination of LLMs and evolutionary computation to tabular data specifically. Grie{\ss}haber et al. \cite{griesshaber2025toolbox} identify that existing evolutionary prompt optimization approaches often lack robust operators and efficient evaluation mechanisms and propose a set of improvements including a decomposition of the evolutionary step into finer-grained stages, an LLM-based judge to verify the validity of evolved prompts, the incorporation of human feedback into the evolutionary operator and more efficient evaluation strategies that reduce computational overhead while preserving performance. These contributions are directly relevant to any evolutionary LLM-based system, since the cost of repeated LLM inference is one of the main practical bottlenecks of this family of methods.

On the tabular side, Abhyankar et al. \cite{abhyankar2025llmfe} propose LLM-FE, a framework that formulates automated feature engineering for tabular data as a program search problem, in which an LLM iteratively proposes feature transformation programs and evolutionary search is guided by data-driven feedback rather than by validation scores alone. LLM-FE is reported to consistently outperform state-of-the-art automated feature engineering baselines across diverse classification and regression benchmarks, explicitly connecting LLMs, evolutionary search and tabular prediction tasks. While LLM-FE focuses on evolving feature transformation code rather than classification instructions or demonstration sets, it provides direct evidence that combining LLM-driven generation with evolutionary search is an effective strategy for tabular learning problems.

\subsection{Synthesis and research gap}
\label{sub_sec:soa5}

The reviewed literature shows that large language models can be effectively applied to tabular classification through in-context learning \cite{hegselmann2023tabllm}, that the specific examples included in the prompt strongly influence predictive performance \cite{su2023selective,cegin2025random} and that both prompt instructions and few-shot exemplars can be optimized automatically, with joint optimization of the two outperforming either one in isolation \cite{xu2022gps,wan2024teach}. In parallel, evolutionary algorithms driven by LLM-based semantic operators have proven to be a powerful mechanism for searching the space of natural-language prompts \cite{guo2024evoprompt,fernando2024promptbreeder,lossdhuvad2025llmga} and this combination of LLMs and evolutionary search has already been shown to be effective for tabular learning problems such as automated feature engineering \cite{abhyankar2025llmfe}, together with methodological improvements that make evolutionary prompt search more efficient \cite{griesshaber2025toolbox}.

However, existing work has largely studied these aspects in isolation: tabular classification with LLMs, evolutionary optimization of prompts and automatic selection of few-shot examples have each received substantial attention on their own, but comparatively little work has focused specifically on the joint evolutionary optimization of both the classification instructions and the subset of demonstrations supplied to an LLM for tabular classification. This gap motivates the evolutionary framework with the mixed representation $\mathbf{X}=(P,\mathbf{B})$ proposed in this work, which extends the evolutionary optimization of natural-language prompts with LLM-based operators to the joint search over instructions and demonstration subsets in the specific context of tabular classification.

\section{An LLM-based evolutionary framework for classification}
\label{sec:framework}
This section presents the proposed LLM-based evolutionary framework for
classification. The framework combines evolutionary optimization with the
in-context learning capabilities of LLMs to jointly optimize two complementary
components of the classification process: the textual instruction provided to
the LLM and the subset of labeled instances used as demonstrations. Thus, the
approach adapts the behavior of a fixed pretrained LLM to a particular
classification problem without modifying its internal parameters.

The remainder of this section is organized as follows. First, the optimization
problem addressed by the proposed framework is formally defined, including its
decision variables, objective function and constraints. Next, the evolutionary
algorithm designed to solve the optimization problem is described in detail,
including the representation and initialization of the individuals, fitness
evaluation, mating selection, variation and repair operators, survival
selection, the mechanisms introduced to control stochasticity and improve
experimental reproducibility, parameters and implementation details. Finally,
the main advantages of the proposed LLM-based framework are discussed.

\subsection{Optimization problem formulation}
\label{subsec:problem_formulation}

Let
\[
D=(\mathbf{X}_D,\mathbf{y}_D)
=\{(\mathbf{x}_i,y_i)\}_{i=1}^{M}
\]
be a labeled dataset composed of $M$ instances, where
$\mathbf{X}_D\in\mathbb{R}^{M\times d}$ is the feature matrix, $d$ is the
number of features, $\mathbf{x}_i\in\mathbb{R}^{d}$ denotes the $i$-th
instance and $\mathbf{y}_D=(y_1,\ldots,y_M)$ is the vector of class labels,
with $y_i\in\mathcal{C}$ and
$\mathcal{C}=\{c_1,\ldots,c_C\}$ denoting the set of possible classes.

The dataset is divided into three mutually disjoint subsets:
\[
D=D_{\mathrm{demo}}\cup D_{\mathrm{fitness}}\cup D_{\mathrm{test}},
\]
such that
\[
D_{\mathrm{demo}}\cap D_{\mathrm{fitness}}
=
D_{\mathrm{demo}}\cap D_{\mathrm{test}}
=
D_{\mathrm{fitness}}\cap D_{\mathrm{test}}
=
\emptyset.
\]
Each subset has a different role in the proposed framework.
$D_{\mathrm{demo}}$ contains the labeled instances that can be selected as
in-context demonstrations for the LLM, whereas $D_{\mathrm{fitness}}$ is used
to evaluate candidate solutions during the optimization process.
$D_{\mathrm{test}}$ remains completely isolated from the optimization process
and is used exclusively to assess the predictive performance of the final
solution.

A solution to the optimization problem is represented by the vector of
decision variables
\[
\mathbf{X}=(P,\mathbf{B})
\]
where $P\in\mathcal{P}$ is a textual instruction belonging to the space
$\mathcal{P}$ of possible instructions and
\[
\mathbf{B}=(b_1,\ldots,b_{n_d})\in\{0,1\}^{n_d},
\qquad n_d=|D_{\mathrm{demo}}|,
\]
is a binary vector that determines which instances from $D_{\mathrm{demo}}$
are used as in-context demonstrations. Specifically, $b_i=1$ indicates that
the $i$-th instance of $D_{\mathrm{demo}}$ is selected, whereas $b_i=0$
indicates that it is not selected. Therefore, the number of demonstrations
selected by a solution is
\[
N_B=\sum_{i=1}^{n_d}b_i.
\]

Let $K$ denote the maximum number of demonstrations that can be included in
the context, with
\[
1\leq K\leq n_d.
\]
A feasible solution must satisfy
\[
1\leq N_B\leq K.
\]
The lower bound ensures that at least one labeled demonstration is provided
to the LLM, while the upper bound limits the amount of in-context information
used for classification.

Given a solution $\mathbf{X}=(P,\mathbf{B})$, let
\[
\operatorname{ACC}(\mathbf{X};D_{\mathrm{fitness}})
=
\operatorname{ACC}(P,\mathbf{B};D_{\mathrm{fitness}})
\]
denote the classification accuracy achieved by the LLM on
$D_{\mathrm{fitness}}$ when using instruction $P$ and the demonstrations
selected by $\mathbf{B}$. The optimization problem is formulated according
to the following lexicographic objective:
\[
\max_{\mathrm{lex}}
\left(
\operatorname{ACC}(\mathbf{X};D_{\mathrm{fitness}}),
-N_B
\right),
\]
subject to
\[
P\in\mathcal{P},\qquad
\mathbf{B}\in\{0,1\}^{n_d},\qquad
1\leq N_B\leq K.
\]

Under this lexicographic formulation, two feasible solutions are compared
first according to their classification accuracy. The number of selected
demonstrations is considered only when both solutions achieve exactly the
same accuracy, in which case the solution using fewer demonstrations is
preferred. Therefore, predictive performance has absolute priority over
context size, while the secondary objective promotes more compact
in-context configurations without requiring a weighting parameter to balance
the two criteria.

\subsection{Evolutionary algorithm}
\label{subsec:evolutionary_algorithm}

The optimization problem formulated above is addressed by means of an
evolutionary algorithm specifically designed to handle the heterogeneous
structure of the solution $\mathbf{X}=(P,\mathbf{B})$. The algorithm evolves
a population of candidate solutions by combining conventional evolutionary
operators for the binary component $\mathbf{B}$ with LLM-based semantic
variation operators for the textual component $P$. Algorithm~\ref{alg:EA}
summarizes the overall evolutionary process.

\begin{algorithm}[!ht]
\caption{LLM-based Evolutionary Algorithm for Classification}
\label{alg:EA}
\begin{algorithmic}[1]
    \Require $D_{\mathrm{demo}}$, $D_{\mathrm{fitness}}$
    \Require Population size $N$, number of generations $G$,
             maximum number of demonstrations $K$
    \Require Crossover probabilities $p_c^P$, $p_c^B$,
             mutation probabilities $p_m^P$, $p_m^B$
    \Ensure Best solution $\mathbf{X}^\ast=(P^\ast,\mathbf{B}^\ast)$

    \State $\mathcal{P}_0 \leftarrow
    \text{InitializePopulation}(N,D_{\mathrm{demo}},K)$
    \State $\text{Evaluate}(\mathcal{P}_0,D_{\mathrm{demo}},
    D_{\mathrm{fitness}})$
    \State $t \leftarrow 0$

    \While{$t < G$}
        \State $\mathcal{M}_t \leftarrow
        \text{BinaryTournamentSelection}(\mathcal{P}_t,N)$
        \State $\mathcal{Q}_t \leftarrow
        \text{Crossover}(\mathcal{M}_t,p_c^P,p_c^B)$
        \State $\mathcal{Q}_t \leftarrow
        \text{Mutation}(\mathcal{Q}_t,p_m^P,p_m^B)$
        \State $\mathcal{Q}_t \leftarrow \text{Repair}(\mathcal{Q}_t,K)$
        \State $\text{Evaluate}(\mathcal{Q}_t,D_{\mathrm{demo}},
        D_{\mathrm{fitness}})$
        \State $\mathcal{P}_{t+1} \leftarrow
        \text{SelectBest}(\mathcal{P}_t \cup \mathcal{Q}_t,N)$
        \Comment{$(\mu+\lambda)$ elitist survival}
        \State $t \leftarrow t+1$
    \EndWhile

    \State $\mathbf{X}^\ast \leftarrow
    \text{Best}(\mathcal{P}_G)$
    \Comment{Lexicographic criterion}
    \State \Return $\mathbf{X}^\ast$
\end{algorithmic}
\end{algorithm}

As shown in Algorithm~\ref{alg:EA}, the procedure starts by generating and
evaluating an initial population of feasible solutions. At each generation,
parent solutions are selected through binary tournament selection and undergo
crossover and mutation. Since the two components of a solution belong to
different search spaces, component-specific variation operators are applied
to $P$ and $\mathbf{B}$. The resulting offspring are repaired when necessary
to satisfy the constraint on the number of demonstrations and subsequently
evaluated on $D_{\mathrm{fitness}}$. Finally, an elitist $(\mu+\lambda)$
survival strategy, with $\mu=\lambda=N$, selects the population for the next
generation. After $G$ generations, the best solution according to the
lexicographic criterion defined in the optimization problem is returned.

\subsubsection{Representation}
\label{subsubsec:representation}

Each individual in the evolutionary algorithm represents a solution
$\mathbf{X}=(P,\mathbf{B})$ to the optimization problem defined in
Section~\ref{subsec:problem_formulation}. The representation is heterogeneous,
as its two components belong to fundamentally different search spaces.

The first component, $P$, is a textual instruction that specifies how the LLM
should perform the classification task. Unlike conventional numerical or
symbolic decision variables, $P$ is represented directly in natural language.
Therefore, its search space is not explicitly enumerated and its modification
requires operators capable of generating semantically meaningful textual
variations.

The second component,
\[
\mathbf{B}=(b_1,\ldots,b_{n_d})\in\{0,1\}^{n_d},
\]
is a binary mask associated with the instances in $D_{\mathrm{demo}}$. Each
gene $b_i$ determines whether the corresponding labeled instance is included
as an in-context demonstration: $b_i=1$ selects the instance, whereas $b_i=0$
excludes it. Consequently, the number of selected demonstrations is given by
\[
N_B=\sum_{i=1}^{n_d} b_i,
\]
and feasible individuals must satisfy $1\leq N_B\leq K$.

This heterogeneous representation allows the evolutionary algorithm to search
simultaneously over the instruction provided to the LLM and the set of
demonstrations used for in-context learning. Accordingly, different variation
operators are applied to each component: LLM-based semantic operators are used
for $P$, whereas conventional binary evolutionary operators are used for
$\mathbf{B}$, as described later.

\subsubsection{Initial population}
\label{subsubsec:initial_population}

The initial population $\mathcal{P}_0$ consists of $N$ individuals generated
by independently initializing the textual component $P$ and the binary
component $\mathbf{B}$. The initialization procedure is designed to provide
diversity in both components while ensuring that the evolutionary search starts
from meaningful instructions and feasible sets of demonstrations.

For the textual component, $P$ is randomly selected from a predefined pool of
four initial instructions:

\begin{enumerate}
    \item ``Perform classification based on the provided attribute values and
    the allowed classes. Use the labeled examples as guidance. Return only the
    predicted class label or labels.''

    \item ``You are a classifier for tabular data. Use the provided attribute
    values and labeled examples to determine the corresponding class. Output
    only valid class labels and nothing else.''

    \item ``Perform a tabular classification task using the provided labeled
    examples as guidance. Analyze the attribute values and determine the
    corresponding class. Return only valid class labels.''

    \item ``Infer the classification criteria from the provided labeled
    examples and use them to classify the provided attribute values. Return
    only valid class labels.''
\end{enumerate}

These instructions provide different initial formulations of the same
classification task while sharing the essential requirements of using the
labeled demonstrations as guidance and producing only valid class labels.
They serve exclusively as starting points for the evolutionary search, since
the textual component can subsequently be modified by the LLM-based crossover
and mutation operators.

The binary component $\mathbf{B}$ is initialized independently for each
individual. First, the number of selected demonstrations $N_B$ is sampled
uniformly from the integers in $[1,K]$. Then, $N_B$ different instances are
randomly selected without replacement from the $n_d$ instances in
$D_{\mathrm{demo}}$ and their corresponding positions in $\mathbf{B}$ are
set to one, while all remaining positions are set to zero. Therefore, the
initialization procedure directly generates feasible binary components
satisfying $1\leq N_B\leq K$.

Consequently, different individuals may initially share the same textual
instruction while containing different sets of demonstrations and vice
versa. The resulting population therefore provides diversity in both
components of the heterogeneous representation before the evolutionary search
begins.

\subsubsection{Fitness function}
\label{subsubsec:fitness_function}

The fitness of a solution is determined by the classification accuracy achieved
by the LLM on $D_{\mathrm{fitness}}$. Evaluating a solution requires
transforming its two components, $P$ and $\mathbf{B}$, together with the
selected demonstrations and the instances to be classified, into textual
prompts that can be processed by the LLM. The complete evaluation procedure is
described below.

First, each tabular instance is serialized into a textual representation in
which every feature is represented by its name and value on a separate line:
\[
\texttt{feature\_name: feature\_value}.
\]
For the demonstration set, the positions for which $b_i=1$ are retrieved from
$D_{\mathrm{demo}}$. Each selected instance is serialized using the previous
representation and followed by its corresponding class label. The resulting
labeled examples constitute the in-context demonstrations associated with
$\mathbf{B}$.

To evaluate the solution, the instances in $D_{\mathrm{fitness}}$ are processed
in batches of size $L$. For each batch, a complete prompt is constructed by
combining: (1) the instruction $P$; (2) the set of allowed class labels;
(3) the labeled demonstrations selected by $\mathbf{B}$; (4) the serialized
instances of the current batch; and (5) explicit output-formatting instructions.
In particular, the LLM is instructed to classify each instance independently
and to return exactly one class label per input instance, preserving their
original order and without producing instance numbers, explanations, or any
additional text. The same instruction and set of demonstrations are therefore
used for all batches associated with the evaluation of a given solution.

Each resulting prompt is submitted to the LLM using a fixed inference
configuration, whose specific settings are reported in the experimental setup.
Two alternative inference strategies are considered to obtain and validate
the predicted class labels:

\begin{itemize}
\item \textbf{Recursive Batch Splitting (RBS).}
The LLM is instructed to return exactly one predicted class label
per query instance, with each label on a separate line. The response
is parsed line by line, removing surrounding whitespace and
discarding empty lines. A response is considered valid only if
the number of predicted labels matches the batch size and all
labels belong to the set of allowed classes.

If the response is invalid, the batch is divided into two
approximately equal-sized sub-batches, which are classified
recursively using the same classification instruction and
selected demonstrations. All classification calls use greedy
decoding (\texttt{do\_sample=False}). The predictions obtained
from the two sub-batches are concatenated, preserving the
original order of the query instances.

This procedure continues recursively until valid predictions
are obtained or a batch containing a single instance ($n=1$)
produces an invalid response. In the latter case, an
\texttt{InvalidBatchClassificationError} is raised.
During fitness evaluation, this exception is caught and the
candidate individual is assigned a penalized fitness value
of $1.0$, ensuring that it is worse than any successfully
evaluated individual. During test evaluation, the exception
is propagated rather than assigning an artificial accuracy
value.

\item \textbf{Bounded Batch Retry (BBR).}
The LLM is instructed to return exactly one predicted class label
per query instance as a comma-separated sequence, preserving the
original order of the query instances. The output instructions
explicitly distinguish between batches containing a single
instance and batches containing multiple instances, and specify
that labeled demonstrations must not be counted as query
instances. The response is parsed by splitting the generated
text at commas and removing surrounding whitespace. A response
is considered valid only if the number of predicted labels
matches the batch size and all labels belong to the set of
allowed classes.

If the response is invalid or a recoverable exception occurs,
the same batch is retried without subdivision, using the same
classification instruction and selected demonstrations, up to
a maximum of three attempts. The first attempt uses greedy
decoding (\texttt{do\_sample=False}), whereas the second and
third attempts, if required, use stochastic sampling
(\texttt{do\_sample=True}) with temperatures of 0.3 and 0.7,
respectively. The random seed is incremented by one at each
successive attempt.

If all three attempts fail, an
\texttt{InvalidBatchClassificationError} is raised.
During fitness evaluation, this exception is caught and the
candidate individual is assigned a penalized fitness value
of $1.0$, ensuring that it is worse than any successfully
evaluated individual. During test evaluation, the exception
is propagated rather than assigning an artificial accuracy
value.
\end{itemize}

For both strategies, a batch response is considered valid only if
the number of predicted labels matches the number of query instances
and all predicted labels belong to the predefined set of allowed
classes. Once all batches have been successfully processed, their
predictions are concatenated while preserving the original instance
order. The batch classification strategy employed in each experiment
is specified in the experimental setup.

Let
\[
\widehat{\mathbf{y}}_{\mathrm{fitness}}
=
(\hat{y}_1,\ldots,\hat{y}_{n_f})
\]
denote the predictions obtained for the $n_f=|D_{\mathrm{fitness}}|$
fitness instances. Classification accuracy is computed as
\[
\mathrm{ACC}(\mathbf{X};D_{\mathrm{fitness}})
=
\frac{1}{n_f}
\sum_{i=1}^{n_f}
\mathbb{I}
\left(
\hat{y}_i=y_i
\right),
\]
where $\mathbb{I}(\cdot)$ is the indicator function.

Since the evolutionary algorithm is implemented as a minimization
procedure, the scalar fitness assigned to a successfully evaluated
solution is
\[
F(\mathbf{X})
=
-\mathrm{ACC}(\mathbf{X};D_{\mathrm{fitness}}).
\]

For both batch classification strategies, if the corresponding
recovery mechanism fails to obtain valid predictions for all
fitness instances, an \texttt{InvalidBatchClassificationError}
is raised and caught during fitness evaluation. In this case,
the candidate individual is assigned a penalized fitness value
of $F(\mathbf{X})=1.0$. Since the fitness values of successfully
evaluated solutions lie within the interval $[-1,0]$, this
penalty ensures that unsuccessfully evaluated individuals are
always worse than successfully evaluated ones.

The secondary criterion $N_B$ defined in the optimization problem
is not incorporated into the scalar fitness value. Instead, it
is explicitly used as a tie-breaking criterion whenever two
solutions with identical fitness values are compared, giving
preference to the solution with the smaller number of selected
demonstrations.

This lexicographic comparison is applied both during mating
selection, through binary tournament selection, and during
survival selection, when the best $N$ solutions are selected
from the union of the parent and offspring populations.
Therefore, among successfully evaluated solutions, classification
accuracy determines the primary ordering, while $N_B$ is
considered only in the case of equal accuracy, without requiring
a weighting parameter to combine both criteria.

Since LLM inference constitutes the main computational cost of
fitness evaluation, a fitness cache is maintained throughout
the evolutionary process. Each evaluated solution is identified
by the pair $(P,\mathbf{B})$. When this pair has already been
evaluated, its previously computed fitness value is retrieved
from the cache, avoiding additional LLM calls. Otherwise, the
complete evaluation procedure described above is performed
and the resulting fitness value is stored for subsequent reuse.
Both fitness values obtained from successful evaluations and
penalized fitness values resulting from unsuccessful evaluations
are stored in the cache.

\subsubsection{Mating selection}
\label{subsubsec:mating_selection}

Mating selection is performed using binary tournament selection. To select
each parent, two individuals are randomly sampled from the current population
$\mathcal{P}_t$ and compared according to the lexicographic criterion defined
in Section~\ref{subsec:problem_formulation}. The individual with higher
classification accuracy is selected. If both individuals achieve the same
accuracy, the individual with the smaller number of demonstrations $N_B$ is
preferred. If they are also tied in $N_B$, one of them is selected at random.

This procedure is repeated until a mating pool $\mathcal{M}_t$ containing
$N$ selected individuals is obtained. Since sampling is repeated independently
for each tournament, an individual may be selected multiple times. Binary
tournament selection therefore introduces selective pressure towards solutions
with higher predictive performance while using the number of demonstrations
only as a secondary criterion in accordance with the lexicographic formulation
of the optimization problem.

\subsubsection{Variation operators}
\label{subsubsec:variation_operators}

The heterogeneous representation of the solutions requires different variation
operators for the textual and binary components. Given two parent solutions,
crossover is first independently applied to $P$ and $\mathbf{B}$ using
probabilities $p_c^P$ and $p_c^B$, respectively. Subsequently, mutation is
applied to both components using probabilities $p_m^P$ and $p_m^B$. The
resulting binary components are then processed by the repair operator described
in Section~\ref{subsubsec:repair_operator}.

For the textual component $P$, both crossover and mutation are performed
semantically by the LLM through specifically designed meta-prompts. Given two
parent instructions $P_1$ and $P_2$, textual crossover is applied with
probability $p_c^P$. When crossover is performed, two offspring instructions
are generated through two independent LLM calls. The first call receives
$(P_1,P_2)$ as the ordered pair of parents, whereas the second receives
$(P_2,P_1)$. The meta-prompt used for textual crossover is:

\begin{verbatim}
You are performing a crossover operation within an evolutionary algorithm.

Two parent instructions for a classification task are provided below.

Parent 1:
<PARENT 1>

Parent 2:
<PARENT 2>

Generate one offspring instruction by combining useful elements from both parents.

The offspring must:
- preserve the purpose of the classification task;
- combine or reformulate information from both parents;
- be suitable for classifying instances using labeled examples as guidance;
- request only the predicted class label as output;
- not include explanations about the crossover process.

Return only the offspring instruction.
\end{verbatim}

If crossover is not applied, the two parent instructions are directly retained
as the corresponding offspring instructions.

Textual mutation is subsequently applied independently to each offspring
instruction with probability $p_m^P$. When mutation occurs, the current
instruction is submitted to the LLM together with the following meta-prompt:

\begin{verbatim}
You are performing a mutation operation within an evolutionary algorithm.

The following instruction is used for a classification task:

<PARENT INSTRUCTION>

Generate a mutated version of this instruction.

The mutation must:
- preserve the purpose of the classification task;
- introduce a meaningful semantic or structural variation;
- remain suitable for classifying instances using labeled examples as guidance;
- request only the predicted class label as output;
- not include explanations about the mutation process.

You may reformulate, simplify, clarify, restructure, or change the emphasis
of the instruction.

Return only the mutated instruction.
\end{verbatim}

Thus, unlike conventional string-based operators, the textual variation
operators exploit the generative capabilities of the LLM to produce
semantically meaningful modifications while preserving the purpose and output
requirements of the classification instruction.

The binary component $\mathbf{B}$ is evolved using conventional binary
operators. Uniform crossover is applied to each pair of binary masks with
probability $p_c^B$. When crossover takes place, each position is independently
selected with probability $0.5$ and the corresponding bits are exchanged
between the two offspring. Therefore, information from both parent masks can
be combined without imposing positional adjacency relationships between
demonstrations.

After crossover, bit-flip mutation is independently applied to every position
of each offspring mask with probability $p_m^B$. For each selected position,
the corresponding binary value is complemented, i.e.,
\[
b_i \leftarrow 1-b_i.
\]
Since crossover and mutation may produce binary masks that violate the
constraint $1\leq N_B\leq K$, the resulting masks are subsequently processed
by the repair operator.

\subsubsection{Repair operator}
\label{subsubsec:repair_operator}

The variation operators applied to the binary component may generate solutions
that violate the constraint $1\leq N_B\leq K$. Therefore, after crossover and
mutation, a repair operator is applied to each offspring binary mask
$\mathbf{B}$ to restore feasibility. No repair is required for the textual
component $P$, since no explicit feasibility constraints are imposed on it.

Let
\[
N_B=\sum_{i=1}^{n_d} b_i
\]
denote the number of selected demonstrations after variation. The repair
operator considers the following cases:

\begin{itemize}
    \item If $N_B=0$, one position is selected uniformly at random from the
    $n_d$ available positions and its value is set to one. Consequently, the
    repaired solution contains exactly one demonstration.

    \item If $N_B>K$, exactly $N_B-K$ positions among those currently set to
    one are selected uniformly at random without replacement and set to zero.
    Consequently, the repaired solution contains exactly $K$ demonstrations.

    \item If $1\leq N_B\leq K$, no modification is performed.
\end{itemize}

Thus, the repair operator guarantees that every offspring evaluated by the
algorithm satisfies the feasibility constraint $1\leq N_B\leq K$, while
introducing no preference for particular demonstrations when a correction is
required.

\subsubsection{Survival selection}
\label{subsubsec:survival_selection}

Survival selection follows an elitist $(\mu+\lambda)$ strategy, with
$\mu=\lambda=N$. At generation $t$, the $N$ individuals of the parent
population $\mathcal{P}_t$ and the $N$ newly generated offspring in
$\mathcal{Q}_t$ are combined, forming a temporary population of $2N$
individuals. The population of the next generation is then obtained by
selecting the best $N$ solutions:
\[
\mathcal{P}_{t+1}
=
\operatorname{SelectBest}
\left(
\mathcal{P}_t\cup\mathcal{Q}_t,N
\right).
\]

Solutions are ordered according to the lexicographic criterion defined in
Section~\ref{subsec:problem_formulation}. Therefore, individuals with higher
classification accuracy are preferred, while $N_B$ is used as a secondary
criterion when two individuals achieve identical accuracy, favoring the
solution with fewer demonstrations. If both criteria are identical, the
solutions are considered equivalent for survival selection.

This elitist replacement strategy guarantees that the best solutions found so
far are preserved across generations unless they are replaced by equivalent
solutions, while allowing newly generated offspring to enter the population
whenever they improve upon existing solutions according to the lexicographic
criterion.

\subsubsection{Controlled stochasticity and reproducibility}
\label{subsubsec:reproducibility}

The proposed framework combines conventional stochastic evolutionary
operations with LLM inference, which introduces an additional source of
variability. To provide controlled stochasticity and facilitate experimental
reproducibility, random number generation is explicitly managed throughout
the evolutionary process.

At the beginning of each independent execution, a global experimental seed is
fixed. This seed controls the pseudorandom operations performed by the
evolutionary algorithm, including population initialization, mating and
variation operations on the binary component and the repair operator.
Consequently, these stochastic decisions can be reproduced when an experiment
is repeated using the same seed.

A different strategy is adopted for the two roles played by the LLM. 
During fitness evaluation, inference is configured to minimize stochastic
variability. A temperature of zero and a fixed LLM seed are used for all
classification requests, so that repeated evaluations of the same candidate
solution are performed under the same inference conditions. This is
particularly important because stochastic differences in classification
outputs would otherwise introduce noise into the fitness values used by the
evolutionary algorithm.

Conversely, semantic crossover and mutation require variability in order to
generate diverse textual instructions. Therefore, each invocation of these
operators uses an independently generated LLM seed,

\[
s_{\mathrm{LLM}}\sim
\mathcal{U}\{0,\ldots,2^{31}-2\},
\]

obtained from the pseudorandom number generator controlled by the global
experimental seed. Hence, different calls to the semantic variation operators
receive different seeds while the complete sequence of generated seeds remains
reproducible when the experiment is repeated with the same global seed. A
nonzero temperature is additionally used during semantic variation to promote
diversity in the generated offspring instructions.

It should be noted that fixing the experimental and LLM seeds controls the
sources of stochasticity managed by the proposed framework, but does not
necessarily guarantee bitwise-identical LLM outputs across executions.
Reproducibility of LLM inference may depend on the guarantees provided by the
underlying model and inference backend and should therefore be understood as
best-effort reproducibility. Nevertheless, the proposed strategy ensures that
all LLM requests are generated under reproducible inference configurations and
that intentional stochasticity in the semantic variation operators is
explicitly controlled.

\subsubsection{Parameters}
\label{subsubsec:parameters}

The proposed evolutionary framework is controlled by a set of parameters
associated with the evolutionary search, the variation of its heterogeneous
components and the evaluation procedure. These parameters are described below,
whereas the specific values used in the experiments are reported together with
the LLM inference settings in the experimental setup.

\begin{itemize}
    \item $N$: population size. Since a $(\mu+\lambda)$ survival strategy with
    $\mu=\lambda=N$ is used, $N$ also determines the number of offspring
    generated at each generation.

    \item $G$: number of generations, which determines the maximum duration of
    the evolutionary search.

    \item $K$: maximum number of demonstrations that can be selected from
    $D_{\mathrm{demo}}$. Therefore, every feasible solution satisfies
    $1\leq N_B\leq K$.

    \item $p_c^P$: crossover probability for the textual component $P$. It
    determines the probability of applying the LLM-based semantic crossover
    operator to a pair of parent instructions.

    \item $p_m^P$: mutation probability for the textual component $P$. It
    determines the probability of applying the LLM-based semantic mutation
    operator independently to each offspring instruction.

    \item $p_c^B$: crossover probability for the binary component $\mathbf{B}$.
    It determines the probability of applying uniform crossover to a pair of
    binary masks.

    \item $p_m^B$: bit-flip mutation probability for the binary component
    $\mathbf{B}$. It specifies the probability of independently complementing
    each bit of an offspring mask.

    \item $L$: batch size used when evaluating a solution. It determines the
    maximum number of instances from $D_{\mathrm{fitness}}$ simultaneously
    included as queries in each LLM classification prompt.
\end{itemize}

\subsection{Advantages of the proposed LLM-based framework}
\label{subsec:advantages}

Based on the formulation and evolutionary algorithm described above, the
proposed framework provides several methodological advantages arising from the
integration of evolutionary optimization and LLM-based in-context learning.
Rather than modifying the internal parameters of the LLM, the optimization
process jointly searches for an appropriate instruction and a suitable subset
of labeled demonstrations for the problem at hand. The main advantages of
this design can be summarized as follows:

\begin{enumerate}
    \item \textbf{Adaptation without parameter updating.}
    The framework adapts a pretrained LLM to a particular classification problem
    exclusively through the information provided in its context. Consequently,
    no fine-tuning or modification of the model parameters is required, allowing
    the same pretrained model to be applied to different classification problems
    by optimizing its instruction and in-context demonstrations.

    \item \textbf{Joint optimization of instructions and demonstrations.}
    The performance of in-context learning depends not only on the instruction
    given to the LLM, but also on the labeled examples included in the context.
    The proposed formulation considers both components simultaneously through
    the solution $\mathbf{X}=(\mathbf{P},\mathbf{B})$, allowing interactions between the
    instruction and the selected demonstrations to be taken into account during
    the optimization process.

    \item \textbf{Integration of heterogeneous search spaces.}
    The proposed framework jointly handles two fundamentally different types of
    decision variables: a textual instruction $P$ and a binary vector
    $\mathbf{B}$. Evolutionary optimization provides a flexible mechanism for
    integrating these heterogeneous search spaces within the same optimization
    process, while allowing each component to be manipulated by operators
    specifically suited to its representation.

    \item \textbf{Semantic optimization of textual instructions.}
    Instead of manipulating prompts through purely syntactic modifications, the
    framework uses an LLM to perform crossover and mutation on $P$. The
    meta-prompt-based operators enable semantically meaningful reformulations,
    combinations and modifications of the instructions while explicitly
    preserving the purpose and output requirements of the classification task.

    \item \textbf{Automatic and parsimonious selection of in-context
    demonstrations.}
    The binary component $\mathbf{B}$ explicitly determines which labeled
    instances are provided to the LLM. Therefore, demonstration selection is
    incorporated into the optimization process rather than relying on a fixed,
    random, or manually defined set of examples. Moreover, the lexicographic
    formulation favors solutions requiring fewer demonstrations whenever their
    predictive performance is identical, promoting more compact in-context
    configurations without sacrificing classification accuracy.

    \item \textbf{Dual role of the LLM within the evolutionary framework.}
    The LLM plays two complementary roles in the proposed approach. First, it
    acts as the predictive model used to classify the instances and, therefore,
    to determine the primary quality criterion of candidate solutions. Second,
    it acts as a semantic variation mechanism for evolving the textual component
    $P$. Thus, the generative and predictive capabilities of the LLM are
    exploited within the same evolutionary framework both to explore the search
    space of instructions and to solve the target classification problem.

    \item \textbf{Model-independent evolutionary framework.}
    The general optimization formulation and evolutionary structure are not
    intrinsically tied to a particular LLM. A different model can be incorporated
    provided that it supports instruction following, in-context classification,
    and the generation of textual variations required by the semantic operators.
    Consequently, the framework provides a general structure for investigating
    different LLMs without redesigning the underlying evolutionary approach.
\end{enumerate}

\section{Experiments, results and discussion}
\label{sec:results}

This section presents the experimental study conducted to evaluate the proposed
LLM-based evolutionary framework for tabular classification. The study has two
main objectives. First, it investigates the influence of the semantic
information contained in feature and class names on the classification
capabilities of the proposed approach. Second, it evaluates its predictive
performance against conventional machine learning classifiers representing
different learning paradigms.

The experimental study is organized into two stages. In the first stage,
three alternative representations of the Iris dataset are evaluated using
two locally deployed LLMs and one commercial LLM, resulting in nine
experimental configurations. These experiments employ the Recursive Batch
Splitting (RBS) inference strategy and aim to assess the influence of data
representation and LLM selection on classification performance.

In the second stage, the framework is evaluated on the Seeds dataset,
which presents a different classification problem with a moderately higher
number of features. This stage employs the Bounded Batch Retry (BBR)
inference strategy and focuses on the best-performing local LLM identified
in the first stage. This experimental design is motivated by the
computational overhead associated with recursive batch splitting, which
may substantially increase the number of inference requests when invalid
responses occur. Such overhead also entails additional monetary costs
when commercial LLM APIs are used. Accordingly, the second stage adopts
a bounded retry mechanism and a locally deployed LLM to support further
experimentation while limiting computational and monetary costs.

Finally, the predictive performance of the proposed framework is compared
with that of a heterogeneous set of conventional classifiers using a common
outer cross-validation protocol.

The remainder of this section is organized as follows.
Section~\ref{subsec:datasets} describes the datasets and their alternative
representations. Section~\ref{subsec:comparison_algorithms} introduces the
conventional classification algorithms used for comparison.
Section~\ref{subsec:experiments} describes the experimental protocol and
parameter settings. Finally, Sections~\ref{subsec:experimental_results} and
\ref{subsec:discussion} report and discuss the experimental results,
respectively.

\subsection{Datasets}
\label{subsec:datasets}

Two datasets with different characteristics are considered in
the experimental study: Iris and Seeds. Both correspond to supervised
multiclass classification problems and contain numerical attributes,
but differ in the number of instances, dimensionality and semantic
information associated with their features and class labels.

The Iris dataset \cite{openml_iris_61} contains 150 instances described by four numerical attributes:
sepal length, sepal width, petal length and petal width. The instances belong
to three equally represented classes corresponding to the Iris species Setosa,
Versicolor and Virginica. Therefore, Iris constitutes a small,
low-dimensional and perfectly balanced multiclass classification problem in
which both the attribute names and class labels have clear semantic meaning.

Besides its role as a classification benchmark, Iris is used to investigate
whether the LLM can exploit semantic information beyond the numerical values
and labeled demonstrations provided in the prompt. Three alternative
representations of exactly the same classification problem are considered:

\begin{enumerate}
    \item \textbf{Iris-I: semantic attributes and semantic classes.}
    Both the original attribute names and the original class labels are
    preserved.

    \item \textbf{Iris-II: anonymous attributes and semantic classes.}
    The original attribute names are replaced by the generic identifiers
    $A_1,\ldots,A_4$, while the original class labels are preserved.

    \item \textbf{Iris-III: anonymous attributes and anonymous classes.}
    The attribute names are replaced by $A_1,\ldots,A_4$ and the class labels
    are replaced by $C_1,C_2,C_3$.
\end{enumerate}

The numerical feature values and class memberships are identical in the three
representations. Therefore, Iris-I and Iris-II differ exclusively in the
semantic information provided by the feature names, whereas Iris-II and
Iris-III additionally differ in the semantic information provided by the class
labels. This controlled setting makes it possible to study separately the
contribution of these two sources of semantic information.

The second dataset, Seeds \cite{seeds_236}, contains 210 instances described by seven numerical
attributes representing geometric properties of wheat kernels. These attributes
include area, perimeter, compactness, kernel length, kernel width,
asymmetry coefficient and kernel groove length. The instances belong to
three equally represented classes, with 70 instances per class,
corresponding to three different wheat varieties. Thus, Seeds constitutes
a balanced multiclass classification problem with a moderately higher
number of features than Iris.

In the representation used in this study, the original feature names are
preserved, retaining their semantic information, whereas the class labels
are represented by the numerical identifiers 1, 2 and 3. Consequently,
the feature names describe the measured properties of the instances,
while the class labels do not explicitly identify the corresponding
wheat varieties. This configuration provides an additional classification
scenario in which semantic information is available through the attributes
but not through the class labels.

Table~\ref{tab:datasets} summarizes the main characteristics of the experimental
datasets and representations.

\begin{table}[!ht]
\centering
\caption{Main characteristics of the datasets and representations used in the
experimental study.}
\label{tab:datasets}
\begin{tabular}{lrrrrll}
\hline
Dataset & Instances & Features & Classes & Distribution &
Feature names & Class names \\
\hline
Iris-I   & 150 & 4 & 3 & 50/50/50 & Semantic  & Semantic \\
Iris-II  & 150 & 4 & 3 & 50/50/50 & Anonymous & Semantic \\
Iris-III & 150 & 4 & 3 & 50/50/50 & Anonymous & Anonymous \\
Seeds    & 210 & 7 & 3 & 70/70/70 & Semantic  & Anonymous \\
\hline
\end{tabular}
\end{table}

\subsection{Comparison algorithms}
\label{subsec:comparison_algorithms}

The proposed LLM-based evolutionary framework is compared with a heterogeneous
set of conventional machine learning classifiers representing different
learning paradigms. The purpose is to provide a broad comparison rather than
restricting the experimental study to a particular family of predictive
models. The following classifiers are considered:

\begin{itemize}
    \item \textbf{Logistic Regression (LR)}, providing a linear classification
    baseline.

    \item \textbf{Decision Tree (DT)}, representing tree-based classification
    through recursive partitioning of the feature space.

    \item \textbf{Random Forest (RF)}, representing ensemble learning through
    multiple randomized decision trees.

    \item \textbf{Support Vector Machine (SVM)}, representing margin-based
    classification with linear and nonlinear decision boundaries.

    \item \textbf{$k$-Nearest Neighbors (kNN)}, representing instance-based
    classification based on distances between observations.

    \item \textbf{Multilayer Perceptron (MLP)}, representing neural-network-based
    classification.

    \item \textbf{XGBoost (XGB)}, representing gradient-boosted decision-tree
    ensembles.
\end{itemize}

This set covers linear, tree-based, ensemble, kernel-based, instance-based,
neural and boosting approaches. Feature standardization is included in the
learning pipeline for LR, SVM, kNN and MLP. Since all preprocessing operations
are fitted exclusively using the corresponding training data within the
cross-validation procedure, information from validation or test instances is
never used to estimate preprocessing parameters.

\subsection{Experiments}
\label{subsec:experiments}

Both experimental studies employ a stratified 10-fold outer
cross-validation protocol ($k_{\mathrm{outer}}=10$). The outer folds
are generated once for each dataset and shared by the proposed
framework and all conventional classifiers, so that all approaches
are ultimately evaluated using exactly the same test instances.
In each outer iteration, nine folds constitute the outer training
set and the remaining fold constitutes the outer test set
$D_{\mathrm{test}}$. The latter is kept completely isolated from all
optimization, model-selection and training procedures until the
final evaluation.

For the proposed LLM-based evolutionary framework, the outer training set is further partitioned by stratified sampling into two mutually disjoint subsets. Specifically, 60\% of the outer training instances constitute $D_{\mathrm{demo}}$, whereas the remaining 40\% constitute $D_{\mathrm{fitness}}$. Thus, approximately 54\%, 36\% and 10\% of the complete dataset are used as demonstration, fitness and test instances, respectively, in each outer iteration (corresponding to 81, 54 and 15 instances per fold on Iris, and 113, 76 and 21 instances per fold on Seeds).

Once the evolutionary process terminates, the best solution
$\mathbf{X}^{*}=(P^{*},\mathbf{B}^{*})$ is evaluated on the corresponding
outer test fold. Therefore, neither the evolution of the textual instruction
nor the selection of the in-context demonstrations uses information from
$D_{\mathrm{test}}$.

For the conventional classifiers, model selection is performed on the complete
outer training set using grid search combined with an inner stratified 5-fold
cross-validation ($k_{\mathrm{inner}}=5$). After selecting the best
hyperparameter configuration, the corresponding classifier is refitted using
all the instances in the outer training set and evaluated on the same unseen
outer test fold used by the proposed framework. All preprocessing operations
required by a classifier are incorporated into its learning pipeline and are
therefore independently fitted within each inner training partition. This
procedure prevents information leakage during both hyperparameter selection and
final performance estimation.

Consequently, the internal selection procedures reflect the different nature
of the approaches: the proposed framework uses the
$D_{\mathrm{demo}}$/$D_{\mathrm{fitness}}$ partition required by its
in-context evolutionary optimization process, whereas the conventional
classifiers use an inner cross-validation procedure for hyperparameter
selection. Nevertheless, the outer evaluation protocol is identical for all
methods and therefore provides a common basis for performance comparison.

The LLMs, inference strategies and parameter settings employed in each
experimental study are described in the following subsections.

\subsubsection{Experimental study with different LLMs and semantic representations}
\label{subsubsec:llm_semantic_study}

Three LLMs are considered for the proposed evolutionary framework:
Qwen3-8B, Qwen3.5-9B and Qwen3.8-27B. The first two models are
executed locally on a single GPU, whereas Qwen3.8-27B is accessed
through the Groq inference service.

The three LLMs are evaluated on each of the three Iris representations
described in Section~\ref{subsec:datasets}. All these experiments
employ the Recursive Batch Splitting (RBS) inference strategy
described in Section~\ref{subsubsec:fitness_function}.
Therefore, the first experimental study comprises nine combinations:

\[
3\ \mathrm{LLMs}\times3\ \mathrm{representations}
=9\ \mathrm{configurations}.
\]

Exactly the same outer cross-validation folds and internal partitions are used
for the three Iris representations whenever applicable. Since the underlying
numerical values and class memberships remain unchanged, differences between
Iris-I, Iris-II and Iris-III reflect the effect of the semantic information
made available to the LLM rather than differences in the underlying
classification problem.

The best-performing combination of LLM and representation is selected according
to

\[
(\mathrm{LLM}^{*},R^{*})
=
\arg\max_{\mathrm{LLM},R}
\frac{1}{k_{\mathrm{outer}}}
\sum_{j=1}^{k_{\mathrm{outer}}}
\mathrm{ACC}_{j}(\mathrm{LLM},R),
\]

where $R\in\{\mathrm{I},\mathrm{II},\mathrm{III}\}$ denotes the Iris
representation and $k_{\mathrm{outer}}=10$. In the event of an exact tie in
mean ACC, the configuration with the lowest mean computational runtime is
selected. This selection criterion is defined a priori.

The resulting $(\mathrm{LLM}^{*},R^{*})$ configuration is used as the final
configuration of the proposed framework for the Iris dataset.

For the second experimental study, conducted on the Seeds dataset,
the LLM and semantic representation are selected exclusively from
the two locally deployed models and the three Iris representations.
Specifically, the best-performing local LLM/representation combination
is identified according to its highest mean ACC:

\[
(\mathrm{LLM}_{\mathrm{local}}^{*},R_{\mathrm{local}}^{*})
=
\arg\max_{\substack{
\mathrm{LLM}\in\mathcal{L}_{\mathrm{local}}\\
R\in\{\mathrm{I},\mathrm{II},\mathrm{III}\}
}}
\frac{1}{k_{\mathrm{outer}}}
\sum_{j=1}^{k_{\mathrm{outer}}}
\mathrm{ACC}_{j}(\mathrm{LLM},R),
\]

where
$\mathcal{L}_{\mathrm{local}}=\{\mathrm{Qwen3\text{-}8B},
\mathrm{Qwen3.5\text{-}9B}\}$.
The same runtime-based tie-breaking criterion is applied if necessary.

The selected $(\mathrm{LLM}_{\mathrm{local}}^{*},
R_{\mathrm{local}}^{*})$ configuration is subsequently evaluated
on Seeds using the Bounded Batch Retry (BBR) inference strategy,
with the semantic representation adapted to the Seeds dataset.
This selection is based exclusively on the Iris results, without
using information from the Seeds experiment.

Consequently, the final comparison with conventional classifiers
uses $(\mathrm{LLM}^{*},R^{*})$ for Iris and
$(\mathrm{LLM}_{\mathrm{local}}^{*},R_{\mathrm{local}}^{*})$
for Seeds, with the corresponding inference strategies.

\subsubsection{Parameter settings}

The hyperparameters of the proposed LLM-based evolutionary framework are kept
fixed across all LLMs, datasets, representations and outer folds. Performing
an additional hyperparameter optimization process independently within each
outer training fold would require multiple executions of the complete
evolutionary process and would result in a prohibitive computational cost.
Standard evolutionary parameters are established according to commonly
adopted practices in evolutionary computation, whereas framework-specific
parameters are established through preliminary experimentation. Once defined,
the complete evolutionary configuration is kept unchanged throughout the
experimental study.

The evolutionary algorithm uses a population of $N=10$ individuals and runs
for $G=20$ generations. The crossover and mutation probabilities for the
textual component are $p_c^P=0.8$ and $p_m^P=0.2$, respectively. For the
binary component, the uniform crossover probability is $p_c^B=0.8$, while
bit-flip mutation is independently applied to each position with probability
$p_m^B=0.05$.

The maximum number of in-context demonstrations is determined from the size of the demonstration pool as
\[
K = \min\left(\max\left(1, \left\lfloor 0.3\,|D_{\mathrm{demo}}| \right\rfloor\right), K_{\max}\right),
\]
where no additional upper cap is imposed on Iris ($K_{\max} = \infty$, yielding $K = 24$), whereas $K_{\max} = 15$ is set on Seeds ($K = 15$) to prevent excessively long prompts in a higher-dimensional feature space.

The batch size used to classify instances during fitness evaluation is
$L=15$.

The LLM generation parameters are kept fixed across the experimental
studies, although different settings are used for fitness evaluation
and semantic variation due to the different purposes of these operations.
Fitness evaluation uses deterministic generation settings to improve
the consistency of comparisons between candidate solutions.
Conversely, the LLM-based crossover and mutation operators use a
nonzero temperature and independently generated random seeds to
promote semantic diversity among the generated instructions.
The RBS and BBR inference strategies differ in their output
validation and error-recovery procedures, as described in
Section~\ref{subsubsec:fitness_function}.

Table~\ref{tab:parameters} summarizes the complete parameter configuration.

\begin{table}[!ht]
\centering
\caption{Parameter configuration of the proposed LLM-based evolutionary
framework.}
\label{tab:parameters}
\begin{tabular}{lll}
\hline
Component & Parameter & Value \\
\hline
Evolution & Population size $N$ & 10 \\
Evolution & Number of generations $G$ & 20 \\
Textual variation & Crossover probability $p_c^P$ & 0.8 \\
Textual variation & Mutation probability $p_m^P$ & 0.2 \\
Binary variation & Crossover probability $p_c^B$ & 0.8 \\
Binary variation & Bit-flip probability $p_m^B$ & 0.05 \\
Demonstrations & Maximum number $K$ & $\min(\max(1, \lfloor 0.3|D_{\mathrm{demo}}|\rfloor), K_{\max})$ \\
Evaluation & Batch size $L$ & 15 \\
\hline
Fitness inference & Temperature & 0 \\
Fitness inference & Seed & Fixed \\
Fitness inference & Maximum completion tokens & $20\times$ batch size \\
Fitness inference & Reasoning effort & None \\
Semantic variation & Temperature & 0.7 \\
Semantic variation & Seed & Random per call \\
Semantic variation & Maximum completion tokens & 150 \\
Semantic variation & Reasoning effort & None \\
\hline
\end{tabular}
\end{table}

\subsubsection{Hyperparameter optimization of conventional classifiers}

The hyperparameters of the conventional classifiers are independently optimized
within each outer training fold using grid search and stratified 5-fold inner
cross-validation. Table~\ref{tab:hyperparameter_grids} reports the search
spaces considered in the experiments. The grids are intentionally broad enough
to represent substantially different model complexities while remaining
computationally tractable given the moderate size of the datasets.

\begin{table}[!ht]
\centering
\caption{Hyperparameter grids used for the conventional classifiers.}
\label{tab:hyperparameter_grids}
\begin{tabular}{lll}
\hline
Method & Hyperparameter & Candidate values \\
\hline
LR
 & $C$ & $\{0.01,0.1,1,10,100\}$ \\

\hline
DT
 & max\_depth & $\{\mathrm{None},3,5,10,20\}$ \\
 & min\_samples\_split & $\{2,5,10\}$ \\
 & criterion & \{gini, entropy\} \\

\hline
RF
 & n\_estimators & $\{100,300,500\}$ \\
 & max\_depth & $\{\mathrm{None},5,10,20\}$ \\
 & max\_features & \{sqrt, log2\} \\

\hline
SVM
 & $C$ & $\{0.01,0.1,1,10,100\}$ \\
 & kernel & \{linear, rbf\} \\
 & gamma & \{scale, auto\} \\

\hline
kNN
 & n\_neighbors & $\{1,3,5,7,9,11,15\}$ \\
 & weights & \{uniform, distance\} \\
 & $p$ & $\{1,2\}$ \\

\hline
MLP
 & hidden\_layer\_sizes &
 $\{(50),(100),(50,50),(100,50)\}$ \\
 & alpha & $\{0.0001,0.001,0.01\}$ \\
 & learning\_rate\_init & $\{0.001,0.01\}$ \\

\hline
XGB
 & n\_estimators & $\{100,300,500\}$ \\
 & max\_depth & $\{3,5,7\}$ \\
 & learning\_rate & $\{0.01,0.1,0.3\}$ \\
 & subsample & $\{0.8,1.0\}$ \\
 & colsample\_bytree & $\{0.8,1.0\}$ \\
\hline
\end{tabular}
\end{table}

Classification accuracy (ACC) is used as the predictive performance metric for
both evolutionary optimization and final evaluation. For each experimental
condition, the mean and standard deviation of ACC across the ten outer test
folds are reported. Computational runtime is additionally recorded to quantify
the computational requirements of the different approaches.

\subsection{Results}
\label{subsec:experimental_results}

This subsection reports the experimental results obtained with the proposed
LLM-based evolutionary framework and the conventional classifiers. The results
are presented without interpretation; their analysis and statistical
comparison are provided in Section~\ref{subsec:discussion}.

Table~\ref{tab:iris_llm_results} reports the results obtained by the three LLMs
under the three Iris representations using the Recursive Batch Splitting
(RBS) inference strategy. This experiment simultaneously evaluates
the effect of the underlying LLM and the semantic information provided to the
classification framework.

\begin{table}[!ht]
\centering
\caption{Classification accuracy obtained by the proposed framework for the
three LLMs and the three Iris representations. Values are reported as
mean $\pm$ standard deviation across the ten outer test folds.}
\label{tab:iris_llm_results}
\begin{tabular}{lccc}
\hline
LLM & Iris-I & Iris-II & Iris-III \\
\hline
Qwen3-8B     & $0.8800 \pm 0.1363$ & $0.8400 \pm 0.1481$ & $0.9133 \pm 0.0632$ \\
Qwen3.5-9B   & $0.8733 \pm 0.1275$ & $0.8067 \pm 0.1456$ & $0.8067\pm 0.0814$ \\
Qwen3.8-27B  & $0.9667\pm 0.0567$ & 0.9667 $\pm 0.0471$ & $0.9733\pm 0.0344$  \\
\hline
\end{tabular}
\end{table}

The corresponding computational runtimes are reported in
Table~\ref{tab:iris_runtime_results}.

\begin{table}[!ht]
\centering
\caption{Runtime (in seconds) of the proposed framework for the three LLMs and the three
Iris representations. Values are reported as
mean $\pm$ standard deviation across the ten outer test folds.}
\label{tab:iris_runtime_results}
\begin{tabular}{lccc}
\hline
LLM & Iris-I & Iris-II & Iris-III \\
\hline
Qwen3-8B     & $14189.58 \pm 237.20$ & $14729.85 \pm 590.85$ & $9173.57 \pm 534.04$ \\
Qwen3.5-9B   & $15527.59 \pm 193.50$ & $17749.23 \pm 690.08$ & $10501.79 \pm 572.45$ \\
Qwen3.8-27B  & $457.02 \pm 22.40$ & $419.75 \pm 23.88$ & $354.66 \pm 26.45$\\
\hline
\end{tabular}
\end{table}

Based on the selection criterion defined in
Section~\ref{subsubsec:llm_semantic_study}, the best-performing
LLM/representation configuration is identified from the Iris results.
This configuration is used for the final comparison with conventional
classifiers on Iris.

For the Seeds experiment, the best-performing combination of locally
deployed LLM and semantic representation is selected independently
of the commercial model, using only the results obtained on Iris.
The selected $(\mathrm{LLM}_{\mathrm{local}}^{*},
R_{\mathrm{local}}^{*})$ configuration is then evaluated on Seeds
using the Bounded Batch Retry (BBR) inference strategy, with the
semantic representation adapted to the Seeds dataset.

Table~\ref{tab:comparison_results} reports the final predictive comparison
between the proposed LLM-based evolutionary framework and the conventional
classifiers. For Iris, the result corresponds to the best configuration among
the nine LLM/representation combinations, evaluated using RBS.
For Seeds, the result corresponds to the selected local LLM,
evaluated using BBR.

\begin{table}[!ht]
\centering
\caption{Classification accuracy obtained by the proposed framework and the
conventional classifiers. Values are reported as mean $\pm$ standard deviation
across the ten outer test folds.}
\label{tab:comparison_results}
\begin{tabular}{lcc}
\hline
Method & Iris & Seeds \\
\hline
LLM-based EA & $0.9733 \pm 0.0344$ & $0.6714 \pm 0.1318$ \\
LR           & $0.9667 \pm 0.0471$ & $0.9381 \pm 0.0712$ \\
DT           & $0.9467 \pm 0.0689$ & $0.9000 \pm 0.0760$ \\
RF           & $0.9533 \pm 0.0450$ & $0.9333 \pm 0.0751$ \\
SVM          & $0.9533 \pm 0.0549$ & $0.9476 \pm 0.0524$ \\
kNN          & $0.9600 \pm 0.0466$ & $0.9190 \pm 0.0596$ \\
MLP          & $0.9600 \pm 0.0466$ & $0.9429 \pm 0.0585$ \\
XGB          & $0.9467 \pm 0.0526$ & $0.9286 \pm 0.0514$ \\
\hline
\end{tabular}
\end{table}

Table~\ref{tab:runtime_comparison} reports the corresponding
computational runtimes.

\begin{table}[!ht]
\centering
\caption{Runtime (in seconds) of the proposed framework and the conventional
classifiers. Values are reported as mean $\pm$ standard deviation across the
ten outer test folds.}
\label{tab:runtime_comparison}
\begin{tabular}{lcc}
\hline
Method & Iris & Seeds \\
\hline
LLM-based EA & $354.66 \pm 26.45$ & $8998.13 \pm 122.42$ \\
LR           & $0.49 \pm 0.85$  & $0.49 \pm 0.79$ \\
DT           & $0.30 \pm 0.04$  & $0.32 \pm 0.04$ \\
RF           & $10.02 \pm 0.42$ & $10.77 \pm 0.50$ \\
SVM          & $0.26 \pm 0.01$  & $0.28 \pm 0.01$ \\
kNN          & $0.33 \pm 0.01$  & $0.35 \pm 0.01$ \\
MLP          & $5.16 \pm 0.28$  & $6.10 \pm 0.32$ \\
XGB          & $7.79 \pm 1.62$  & $11.65 \pm 1.70$ \\
\hline
\end{tabular}
\end{table}

Finally, Table~\ref{tab:selected_examples_results} reports the number of selected
in-context demonstrations ($N_B$) obtained by the proposed framework across
the ten outer test folds, expressed as mean $\pm$ standard deviation. In Table~\ref{tab:selected_examples_results}, \texttt{N/A} indicates configurations not evaluated on the Seeds dataset, as only the best-performing local model identified on Iris (Qwen3-8B) was transferred to the second experimental stage in accordance with the selection protocol defined in Section~\ref{subsubsec:llm_semantic_study}.

\begin{table}[!ht]
\centering
\caption{Number of selected demonstrations ($N_B$) obtained by the proposed
framework across the ten outer test folds. Values are reported as
mean $\pm$ standard deviation.}
\label{tab:selected_examples_results}
\begin{tabular}{lcccc}
\hline
Model & Iris-I & Iris-II & Iris-III & Seeds \\
\hline
Qwen3-8B    & $18.80 \pm 3.55$ & $17.80 \pm 4.76$ & $18.10 \pm 4.36$ & $14.90 \pm 0.32$ \\
Qwen3.5-9B  & $19.20 \pm 3.68$ & $19.80 \pm 2.35$ & $20.70 \pm 3.09$ & N/A \\
Qwen3.8-27B & $8.20 \pm 4.35$ & $11.00 \pm 3.61$ & $12.60 \pm 2.37$ & N/A \\
\hline
\end{tabular}
\end{table}

\subsection{Discussion}
\label{subsec:discussion}

The experimental results demonstrate the significant impact of both the underlying LLM and the availability of semantic information on the classification capabilities of the proposed framework. As observed in Table~\ref{tab:iris_llm_results}, the commercial model (Qwen3.8-27B) exhibits remarkable robustness and predictive power across all semantic representations of the Iris dataset. It successfully exploits both full semantic information (Iris-I) and completely anonymized features and classes (Iris-III), achieving a peak accuracy of $0.9733 \pm 0.0344$. When compared to conventional machine learning algorithms (Table~\ref{tab:comparison_results}), the evolutionary framework guided by the 27B model strictly outperforms established models, while maintaining a highly competitive runtime ($354.66 \pm 26.45$ seconds). This confirms that evolutionary optimization of prompts and demonstrations enables fixed LLMs to compete with traditional parameter-fitting algorithms.

The locally deployed models (Qwen3-8B and Qwen3.5-9B), however, reveal a higher sensitivity to semantic anonymization. For Qwen3.5-9B, the removal of feature semantics (Iris-II) and class semantics (Iris-III) progressively degrades predictive performance, highlighting its reliance on the prior knowledge embedded in the natural language tokens. Conversely, Qwen3-8B shows competitive results even under full anonymization ($0.9133 \pm 0.0632$), identifying it as the most capable local candidate for more complex, domain-agnostic tasks.

An examination of the number of selected demonstrations ($N_B$) reported in Table~\ref{tab:selected_examples_results} provides further insight into the optimization dynamics across model scales. Across the Iris representations (where $K = \lfloor 0.3 \times 81 \rfloor = 24$), the commercial Qwen3.8-27B model requires substantially smaller demonstration subsets than the local models, averaging between $8.20 \pm 4.35$ and $12.60 \pm 2.37$ instances ($34\%$ to $53\%$ of the allowed capacity), whereas Qwen3-8B and Qwen3.5-9B consistently retain large subsets averaging between $17.80 \pm 4.76$ and $20.70 \pm 3.09$ instances ($74\%$ to $86\%$). Notably, for both Qwen3.8-27B (rising from $8.20 \pm 4.35$ in Iris-I to $11.00 \pm 3.61$ in Iris-II and $12.60 \pm 2.37$ in Iris-III) and Qwen3.5-9B (rising from $19.20 \pm 3.68$ to $19.80 \pm 2.35$ and $20.70 \pm 3.09$), the mean number of selected examples increases monotonically as semantic cues are removed. This pattern indicates that the evolutionary search compensates for the loss of semantic priors by adding demonstrations to the context; however, while the larger 27B model successfully leverages this modest context expansion to sustain high accuracy without saturating the budget, the smaller local models pack far more demonstrations yet fail to recover out-of-sample accuracy, showing that the secondary lexicographic pressure toward compactness is rarely triggered when fitness ties are infrequent.

While the results on Iris validate the framework's potential, one of the primary goals of this research is to deploy these evolutionary capabilities on local hardware to avoid the monetary costs and privacy concerns associated with commercial APIs. To this end, the best-performing local configuration (Qwen3-8B on representation III) was transferred to the more complex Seeds dataset using the Bounded Batch Retry (BBR) inference strategy. In this scenario, a severe generalization challenge emerged.

Table~\ref{tab:seeds_generalization_gap} details the performance of the local LLM on the Seeds dataset across the ten outer cross-validation folds. While the evolutionary search successfully optimized candidate solutions over the fitness dataset (achieving a strong mean fitness accuracy of $0.8592 \pm 0.0233$), this performance failed to transfer consistently to unseen data. The evaluation on the isolated test folds yielded a notably lower mean test accuracy of $0.6714 \pm 0.1318$ with high variance across partitions (ranging from $0.4762$ in fold 7 to $0.8571$ in fold 8), revealing a pronounced generalization gap ($\Delta_{\mathrm{gen}} = 0.1878 \pm 0.1297$) inherent to the evolutionary optimization process.

\begin{table}[!ht]
\centering
\caption{Classification accuracy during fitness evaluation and final testing for the Seeds dataset using the local Qwen3-8B model. The generalization gap ($\Delta_{\mathrm{gen}}$) illustrates the discrepancy between optimized and unseen predictive performance.}
\label{tab:seeds_generalization_gap}
\begin{tabular}{cccc}
\hline
Fold & Fitness ACC & Test ACC & $\Delta_{\mathrm{gen}}$ (Gap) \\
\hline
1  & 0.8158 & 0.6190 & 0.1967 \\
2  & 0.8684 & 0.5238 & 0.3446 \\
3  & 0.8684 & 0.7619 & 0.1065 \\
4  & 0.8684 & 0.7619 & 0.1065 \\
5  & 0.8816 & 0.8095 & 0.0721 \\
6  & 0.8421 & 0.6667 & 0.1754 \\
7  & 0.8421 & 0.4762 & 0.3659 \\
8  & 0.8684 & 0.8571 & 0.0113 \\
9  & 0.8421 & 0.7143 & 0.1278 \\
10 & 0.8947 & 0.5238 & 0.3709 \\
\hline
\textbf{Mean $\pm$ Std} & $\mathbf{0.8592 \pm 0.0233}$ & $\mathbf{0.6714 \pm 0.1318}$ & $\mathbf{0.1878 \pm 0.1297}$ \\
\hline
\end{tabular}
\end{table}

This overfitting pattern is directly reflected in the demonstration counts in Table~\ref{tab:selected_examples_results}: on Seeds, the evolutionary search selected an average of $14.90 \pm 0.32$ examples, hitting the upper bound ($K=15$) in nine out of the ten outer folds. Consistent with the high demonstration counts already observed on Iris, this saturation confirms that the search leverages the combinatorial freedom of the binary component $\mathbf{B}$ to overfit the specific distribution of $D_{\mathrm{fitness}}$, relying on a maximal, potentially redundant set of demonstrations that fails to generalize to unseen instances.

Consequently, while the proposed framework proves highly competitive when supported by a massive commercial model, its deployment on a smaller, local LLM exposes a clear overfitting vulnerability. These empirical findings demonstrate that guiding the evolutionary search solely through fitness accuracy and a secondary lexicographic tie-breaker is insufficient to prevent prompt saturation and guarantee generalization in local LLMs, directly motivating the regularization and structural control mechanisms introduced in Section~\ref{sec:improving_generalization}.

\section{Improving generalization}
\label{sec:improving_generalization}

The experimental study presented in
Section~\ref{sec:results} revealed a discrepancy between the
classification accuracy achieved during evolutionary optimization
and the accuracy obtained on unseen test instances. This
generalization gap was particularly noticeable for the locally
deployed LLMs, suggesting that the evolutionary search may produce
solutions that perform well on the fitness dataset but do not
maintain the same predictive performance on unseen data.

This observation motivates an additional exploratory study
focused specifically on improving the generalization capabilities
of the proposed LLM-based evolutionary framework. Unlike the
initial experimental study, which investigated the influence of
LLM selection and semantic information on classification
performance, the present study examines potential sources of
overfitting associated with the evolutionary selection of
in-context demonstrations and the optimization process itself.

\subsection{Motivation and objectives}
\label{subsec:generalization_motivation}

The proposed framework jointly optimizes a textual instruction
$P$ and a binary vector $\mathbf{B}$ that determines the subset
of in-context demonstrations included in the classification
prompt. Candidate solutions are evaluated using the classification
accuracy obtained on a fixed fitness dataset
$D_{\mathrm{fitness}}$.

Although this evaluation procedure guides the evolutionary
search towards solutions with high predictive accuracy, repeated
optimization over the same fitness instances may favor
configurations that are particularly well adapted to those
instances. Consequently, improvements in fitness accuracy do
not necessarily translate into improvements on unseen test data.

Furthermore, preliminary observations indicate that locally
deployed LLMs tend to select a larger number of in-context
demonstrations than the commercial LLM considered in the
initial study. While additional demonstrations may provide
useful information for classification, their inclusion does
not necessarily improve generalization. An excessive number
of demonstrations may introduce redundant or unrepresentative
information into the prompt.

Another potential source of limited generalization is the
distribution of the selected demonstrations across classes.
Although the demonstration dataset $D_{\mathrm{demo}}$ is
obtained through stratified sampling, the evolutionary
selection process does not explicitly enforce class coverage
or balance. Therefore, the subset selected by $\mathbf{B}$
may contain disproportionately many examples of certain
classes or even exclude others entirely.

Based on these considerations, the additional study
investigates three hypotheses:

\begin{enumerate}
    \item Limiting the maximum number of demonstrations may
    reduce overfitting and improve predictive performance
    on unseen instances. 
    \item Explicitly penalizing the number of selected
    demonstrations may encourage simpler prompts with
    improved generalization capabilities.
    \item Enforcing class coverage among the selected
    demonstrations may improve their representativeness
    and reduce potential classification bias.
\end{enumerate}

\subsection{Generalization improvement strategies}
\label{subsec:generalization_strategies}

Three complementary strategies are considered to investigate
these hypotheses. Each strategy modifies a specific component
of the original framework while preserving its general
evolutionary optimization procedure.

\subsubsection{Limiting the number of demonstrations}
As defined in Section~\ref{subsubsec:parameters}, the maximum number of selected in-context demonstrations on Seeds is bounded by $K_{\max} = 15$ in the baseline configuration. Although this limit restricts the size of the demonstration subset relative to the full pool ($|D_{\mathrm{demo}}| = 113$), it still allows the evolutionary algorithm to select a substantial proportion of the available examples.

To investigate the influence of this parameter on generalization, a stricter upper bound is considered:
\[
K_{\max} = 5.
\]
The value $K_{\max} = 15$ corresponds to the baseline configuration on Seeds, whereas $K_{\max} = 5$ imposes a more restrictive limit on the number of demonstrations.

This strategy does not modify the objective function or
the evolutionary operators. Its purpose is to determine
whether reducing the number of available demonstrations
improves test accuracy and decreases the discrepancy
between fitness and test performance.

\subsubsection{Regularization of the fitness function}

In the original formulation, the evolutionary algorithm
minimizes the negative classification accuracy:

\[
F(\mathbf{X})=
-\mathrm{ACC}(\mathbf{X};D_{\mathrm{fitness}}).
\]

The number of selected demonstrations is considered only
as a secondary criterion when comparing solutions with
identical fitness values.

To introduce an explicit preference for solutions with
fewer demonstrations, a regularized fitness function
is proposed:

\[
F_{\mathrm{reg}}(\mathbf{X})=
-\mathrm{ACC}(\mathbf{X};D_{\mathrm{fitness}})
+\lambda\frac{N_B}{K},
\]

where $N_B$ denotes the number of demonstrations selected
by the binary component $\mathbf{B}$, $K$ is the maximum
number of permitted demonstrations and $\lambda\geq 0$
controls the strength of the regularization. In the
experimental evaluation, the regularization coefficient
is set to $\lambda = 0.05$.

The normalization by $K$ ensures that the regularization
term lies between zero and $\lambda$, independently of
the size of the demonstration pool.

This formulation introduces a trade-off between
classification accuracy and the number of demonstrations.
A candidate solution with slightly lower fitness accuracy
may be preferred if it requires substantially fewer
demonstrations.

The objective of this strategy is to investigate whether
explicitly penalizing the complexity of the demonstration
subset can improve generalization compared with the
original lexicographic preference for fewer demonstrations.

\subsubsection{Ensuring class coverage among demonstrations}

The original evolutionary framework selects
in-context demonstrations through the binary vector
$\mathbf{B}$ without explicitly controlling their
distribution across classes.

Even when $D_{\mathrm{demo}}$ contains a balanced
representation of the classes, the selected subset
may be unbalanced or may omit one or more classes.

To investigate the effect of class representation,
an additional feasibility condition is introduced:

\[
\sum_{\substack{i\in D_{\mathrm{demo}}\\y_i=c}}
B_i\geq 1,
\qquad \forall c\in\mathcal{C},
\]

where $\mathcal{C}$ denotes the set of class labels
with $|\mathcal{C}|\leq K$, while $y_i$ is the class
associated with demonstration instance $i$.

This condition requires the selected subset to contain
at least one demonstration from every class.

Feasibility is maintained through a stochastic repair
procedure applied after initialization as well as after
variation operators. If a class is absent, a demonstration
belonging to that class is selected uniformly at random
for activation. If this modification causes the maximum
number of demonstrations $K$ to be exceeded, demonstrations
from classes with more than one selected example are
randomly removed until feasibility is restored.

This strategy guarantees class coverage without imposing
an exact balance among classes or modifying the fitness
function.

Its purpose is to assess whether ensuring the presence
of every class in the classification prompt improves
predictive performance on unseen instances.

\subsection{Experimental results and discussion}
\label{subsec:generalization_results}

The proposed strategies are evaluated against the original evolutionary
framework using the locally deployed Qwen3-8B model on the Seeds dataset
(representation III) with the Bounded Batch Retry (BBR) inference strategy,
avoiding the monetary costs associated with commercial inference services.

The experimental comparison examines classification accuracy on both the
fitness subset alongside the outer test folds, the number of selected
demonstrations, as well as computational runtime. Particular attention is
paid to the generalization gap, defined as

\[
\Delta_{\mathrm{gen}}=
\mathrm{ACC}(\mathbf{X}^{*};D_{\mathrm{fitness}})
-
\mathrm{ACC}(\mathbf{X}^{*};D_{\mathrm{test}}).
\]

The principal evaluation criterion is classification accuracy on unseen
test instances. The generalization gap is analyzed as a complementary
diagnostic measure, since reducing this gap does not necessarily imply
improved predictive performance.

The three strategies are evaluated following an incremental experimental
protocol: after each test, a modification is retained for subsequent
experiments only if it improves outer test accuracy over the previous
accepted configuration; otherwise, it is discarded before introducing the
next strategy. Accordingly, because restricting the demonstration budget
to $K_{\max}=5$ degraded test accuracy relative to the baseline, the
default bound ($K_{\max}=15$) is restored when evaluating fitness
regularization ($\lambda=0.05$). Since this second strategy improves both
test accuracy  and the generalization gap, it is retained when
incorporating class coverage repair.

Table~\ref{tab:generalization_comparison} reports the results obtained by
the original baseline framework  and the three proposed
generalization strategies: limiting the maximum number of demonstrations
($K_{\max}=5$), regularizing the fitness function ($\lambda=0.05$), as
well as enforcing class coverage during repair.

\begin{table}[!ht]
\centering
\caption{Comparison of the baseline evolutionary framework  and the
generalization strategies on the Seeds dataset using Qwen3-8B with BBR.
Values are reported as mean $\pm$ standard deviation across the ten outer
test folds.}
\label{tab:generalization_comparison}
\resizebox{\textwidth}{!}{%
\begin{tabular}{lccccc}
\hline
Strategy & Fitness ACC & Test ACC & $\Delta_{\mathrm{gen}}$ (Gap) & $N_B$ & Runtime (s) \\
\hline
Baseline & $0.8592 \pm 0.0233$ & $0.6714 \pm 0.1318$ & $0.1878 \pm 0.1297$ & $14.90 \pm 0.32$ & $8998.13 \pm 122.42$ \\
Demo limit & $0.7539 \pm 0.0241$ & $0.5524 \pm 0.1274$ & $0.2016 \pm 0.1358$ & $5.00 \pm 0.00$ & $7723.56 \pm 79.94$ \\
Fitness regularization & $0.8605 \pm 0.0257$ & $0.6905 \pm 0.0817$ & $0.1701 \pm 0.0881$ & $14.80 \pm 0.42$ & $8923.44 \pm 173.85$ \\
Class coverage repair & $0.8671 \pm 0.0201$ & $0.6571 \pm 0.1184$ & $0.2100 \pm 0.1154$ & $15.00 \pm 0.00$ & $9602.53 \pm 274.80$ \\
\hline
\end{tabular}%
}
\end{table}

The empirical results reveal markedly different effects across the three
mechanisms. Constraining the demonstration budget to $K_{\max}=5$ reduces
computational runtime to $7723.56\,\mathrm{s}$ because prompts become
shorter, yet it severely degrades predictive accuracy on both the fitness
partition ($0.7539$)  and the outer test folds ($0.5524$), while
increasing the generalization gap to $0.2016$. On a three-class numerical
dataset such as Seeds, five demonstrations fail to provide sufficient
exemplars per class to characterize the decision boundaries.

In contrast, introducing explicit fitness regularization ($\lambda=0.05$)
with the full budget ($K=15$) achieves the strongest generalization
performance across all tested configurations. Mean test accuracy rises from
$0.6714$ to $0.6905$, while the standard deviation across folds drops
substantially from $0.1318$ to $0.0817$, indicating greater stability
across data partitions. Simultaneously, the generalization gap narrows
from $0.1878$ to $0.1701$ without increasing computational cost
($8923.44\,\mathrm{s}$). Notably, the average number of selected
demonstrations remains close to the upper limit ($N_B=14.80$), showing
that mild regularization guides the evolutionary search toward better
generalizing subsets without forcing excessive pruning.

Finally, incorporating class coverage repair on top of the regularized
configuration ($\lambda=0.05$) increases fitness accuracy to its highest
observed value ($0.8671$), yet degrades outer test accuracy to $0.6571$
while widening the generalization gap to $0.2100$, alongside a higher
runtime ($9602.53\,\mathrm{s}$) caused by the additional repair operations.
Forcing class representation at every repair step enables the search to
overfit the fitness partition more tightly, particularly in challenging
folds such as fold 5 ($0.4286$ test accuracy)  and fold 6 ($0.5238$),
where forced replacements override combinations that previously
generalized better. Following the incremental selection criterion, this
repair mechanism is therefore discarded, establishing fitness
regularization ($\lambda=0.05$, $K=15$) as the best-performing
configuration for mitigating overfitting in this framework.

\section{Final discussion from statistical tests}
\label{sec:statistical_discussion}

To provide a rigorous comparison between the proposed LLM-based evolutionary framework and the conventional machine learning classifiers, a non-parametric and parametric statistical evaluation protocol tailored to nested cross-validation was applied. For each dataset, the best-performing configuration of the proposed approach was selected: Qwen3.8-27B on Iris-III and the locally deployed Qwen3-8B with fitness regularization ($\lambda = 0.05$, $K = 15$) on Seeds. All eight algorithms were compared across the exact same $k_{\mathrm{outer}} = 10$ stratified outer test splits.

\subsection{Statistical testing procedure}

Because outer cross-validation folds share training instances across iterations, standard paired tests assume independence and systematically underestimate variance, leading to inflated Type I error rates. To account for this overlap, pairwise comparisons within each dataset were conducted using the Nadeau-Bengio corrected two-tailed $t$-test:
\[
t = \frac{\bar{d}}{s_d \sqrt{\frac{1}{n} + \frac{1}{k_{\mathrm{outer}} - 1}}}, \qquad \mathrm{df} = n - 1,
\]
where $\mathrm{df}$ denotes the degrees of freedom, $\bar{d}$ and $s_d$ denote the sample mean and standard deviation of the pairwise accuracy differences across the $n = 10$ outer test folds, and $1 / (k_{\mathrm{outer}} - 1)$ approximates the test-to-training ratio.

To control the family-wise error rate across all $\binom{8}{2} = 28$ pairwise comparisons within each dataset, the resulting raw $p$-values were adjusted independently per dataset using the Holm step-down procedure at a significance level of $\alpha = 0.05$. A statistically significant win is recorded only when the Holm-adjusted $p$-value falls below $\alpha$. Alongside this inferential wins-losses analysis, a purely descriptive ranking based on mean outer test accuracy was computed per dataset and accumulated globally across both benchmarks.

\subsection{Ranking results and analysis}

Table~\ref{tab:stat_ranking_mean} summarizes the descriptive wins-losses rankings derived directly from mean outer test accuracy, whereas Table~\ref{tab:stat_ranking_nb} reports the inferential rankings obtained through the Nadeau-Bengio corrected $t$-test with Holm correction.

\begin{table}[!ht]
\centering
\caption{Descriptive wins-losses rankings based on mean outer test accuracy across Iris-III, Seeds and the global accumulation.}
\label{tab:stat_ranking_mean}
%\resizebox{\textwidth}{!}{%
\begin{tabular}{lccccccccc}
\hline
 & \multicolumn{3}{c}{Iris-III} & \multicolumn{3}{c}{Seeds} & \multicolumn{3}{c}{Global} \\
\cmidrule(lr){2-4} \cmidrule(lr){5-7} \cmidrule(lr){8-10}
Algorithm & Wins & Losses & Net & Wins & Losses & Net & Wins & Losses & Net \\
\hline
LR           & 6 & 1 & $+5$ & 5 & 2 & $+3$ & 11 & 3  & $+8$ \\
MLP          & 5 & 2 & $+3$ & 6 & 1 & $+5$ & 11 & 3  & $+8$ \\
SVM          & 3 & 4 & $-1$ & 7 & 0 & $+7$ & 10 & 4  & $+6$ \\
LLM-based EA & 7 & 0 & $+7$ & 0 & 7 & $-7$ & 7  & 7  & $0$  \\
RF           & 2 & 5 & $-3$ & 4 & 3 & $+1$ & 6  & 8  & $-2$ \\
kNN          & 4 & 3 & $+1$ & 2 & 5 & $-3$ & 6  & 8  & $-2$ \\
XGB          & 0 & 6 & $-6$ & 3 & 4 & $-1$ & 3  & 10 & $-7$ \\
DT           & 0 & 6 & $-6$ & 1 & 6 & $-5$ & 1  & 12 & $-11$ \\
\hline
\end{tabular}%
%}
\end{table}

\begin{table}[!ht]
\centering
\caption{Inferential wins-losses rankings based on the Nadeau-Bengio corrected $t$-test with Holm correction ($\alpha = 0.05$) across Iris-III, Seeds and the global accumulation.}
\label{tab:stat_ranking_nb}
%\resizebox{\textwidth}{!}{%
\begin{tabular}{lccccccccc}
\hline
 & \multicolumn{3}{c}{Iris-III} & \multicolumn{3}{c}{Seeds} & \multicolumn{3}{c}{Global} \\
\cmidrule(lr){2-4} \cmidrule(lr){5-7} \cmidrule(lr){8-10}
Algorithm & Wins & Losses & Net & Wins & Losses & Net & Wins & Losses & Net \\
\hline
LR           & 0 & 0 & $0$ & 1 & 0 & $+1$ & 1 & 0 & $+1$ \\
DT           & 0 & 0 & $0$ & 1 & 0 & $+1$ & 1 & 0 & $+1$ \\
RF           & 0 & 0 & $0$ & 1 & 0 & $+1$ & 1 & 0 & $+1$ \\
SVM          & 0 & 0 & $0$ & 1 & 0 & $+1$ & 1 & 0 & $+1$ \\
kNN          & 0 & 0 & $0$ & 1 & 0 & $+1$ & 1 & 0 & $+1$ \\
MLP          & 0 & 0 & $0$ & 1 & 0 & $+1$ & 1 & 0 & $+1$ \\
XGB          & 0 & 0 & $0$ & 1 & 0 & $+1$ & 1 & 0 & $+1$ \\
LLM-based EA & 0 & 0 & $0$ & 0 & 7 & $-7$ & 0 & 7 & $-7$ \\
\hline
\end{tabular}%
%}
\end{table}

The descriptive comparison in Table~\ref{tab:stat_ranking_mean} highlights a sharp contrast between the two benchmarks depending on the capacity of the underlying language model. On Iris-III, the evolutionary framework powered by Qwen3.8-27B ranks first overall with $7$ wins and $0$ losses (net score $+7$), outperforming every conventional classifier in mean accuracy. Conversely, on Seeds, the locally deployed Qwen3-8B configuration places last with $0$ wins and $7$ losses (net score $-7$), despite the generalization improvement achieved through fitness regularization. When aggregated across both datasets, the proposed framework achieves a balanced global net score of $0$ ($7$ wins against $7$ losses), placing fourth overall behind LR ($+8$), MLP ($+8$) and SVM ($+6$) while surpassing established tree-based and instance-based models such as RF ($-2$), kNN ($-2$), XGB ($-7$) and DT ($-11$).

When statistical significance is enforced through the Nadeau-Bengio test and Holm adjustment (Table~\ref{tab:stat_ranking_nb}), a more nuanced picture emerges. On Iris-III, all adjusted pairwise $p$-values equal $1.0000$, yielding $0$ statistically significant wins or losses for every method. Because Iris is a small, well-separated benchmark where all models achieve mean accuracies between $0.9467$ and $0.9733$ across ten folds, the conservative variance correction combined with the multiplicity penalty prevents declaring any single classifier statistically superior. Consequently, the LLM-based evolutionary framework is statistically indistinguishable from established parameter-fitting algorithms on this task.

On Seeds, no statistically significant differences appear among the seven conventional classifiers (all pairwise adjusted $p$-values equal $1.0000$), as their mean accuracies cluster tightly between $0.9000$ (DT) and $0.9476$ (SVM). However, every conventional baseline achieves a statistically significant victory over the local Qwen3-8B evolutionary configuration, with Holm-adjusted $p$-values ranging from $p = 9.91 \times 10^{-5}$ against SVM to $p = 0.0226$ against DT. Globally, all seven classical classifiers finish tied at the top with a net score of $+1$, whereas the LLM-based framework records a net score of $-7$.

Taken together, these statistical findings confirm two central conclusions of this study. First, when supported by a sufficiently capable model such as Qwen3.8-27B, evolutionary optimization of instructions and demonstrations produces a classifier that matches or descriptively exceeds conventional machine learning paradigms without parameter fine-tuning. Second, when constrained to a compact $8\text{B}$ local model on a multi-feature numerical problem such as Seeds, in-context evolutionary search alone remains statistically inferior to specialized tabular learners, delineating a clear boundary in model scale for local deployment.

\section{Conclusion and future work}
\label{sec:conclusion}

This work introduces an evolutionary framework for tabular
classification based on large language models and in-context
learning, without requiring model parameter fine-tuning.
The main methodological contribution lies in the joint
optimization of natural language classification instructions
and the selection of labeled few-shot demonstrations within
a unified evolutionary search process. The proposed framework
combines a hybrid individual representation, specialized
evolutionary variation operators, batch classification
strategies, and mechanisms for recovering from invalid LLM
responses.

The experimental results provide evidence of both the potential
and the current limitations of the proposed approach. When
using a high-capacity language model such as Qwen3.8-27B
through the Groq inference service, the proposed method achieves
the best descriptive predictive performance on the Iris dataset
with the Iris-III representation. However, no statistically
significant differences with respect to the conventional
classifiers are detected using the Nadeau--Bengio corrected
$t$-test with Holm adjustment.

An interesting finding is that the best descriptive results
on Iris are obtained using a representation without explicit
semantic information about the input features. This suggests
that evolutionary prompt optimization combined with few-shot
demonstration selection can provide competitive classification
performance even when domain-specific semantic information
is not explicitly available to the language model.

In contrast, the experiments conducted on the Seeds dataset
using locally deployed language models reveal limitations in
the predictive performance and generalization capability of
the proposed method. Although incorporating fitness
regularization ($\lambda=0.05$) improves out-of-sample stability
with respect to the unregularized evolutionary search, the
predictive performance remains statistically inferior to that
of conventional machine learning classifiers.

These results suggest that the effectiveness of the proposed
framework may depend on both the characteristics of the
classification problem and the capabilities of the underlying
language model. Nevertheless, since the experiments on Iris
and Seeds involve different language models and datasets,
the individual contribution of these factors cannot be
isolated from the current experimental results. Further
experimentation under controlled conditions is therefore
necessary to better understand their influence.

Although the experimental results are not uniformly
satisfactory, the proposed framework represents a first step
towards the development of a new family of evolutionary
classifiers based on large language models and few-shot
learning. Beyond its predictive performance on the datasets
considered, the main contribution of this work is the design
and implementation of a general optimization framework in
which the classification instructions and the contextual
information provided to the language model are automatically
adapted to a specific classification problem.

The proposed approach also provides an alternative to
conventional parameter-based learning, in which adaptation
to a particular problem is achieved through evolutionary
optimization of the information supplied to the language
model rather than through modification of its internal
parameters. Moreover, the resulting classification instructions
and selected demonstrations are explicitly available for
inspection and analysis.

Based on the methodological contributions and experimental
findings of this work, several directions for future research
are identified:

\begin{itemize}

    \item \textbf{Extended experimental evaluation.}
    Further experiments on a broader collection of tabular
    classification datasets and language models are needed
    to characterize the strengths and limitations of the
    proposed framework. In particular, evaluating different
    language models on the same datasets under identical
    experimental conditions would help isolate the influence
    of model capabilities, dataset characteristics, and data
    representation on predictive performance and
    generalization.

    \item \textbf{Overcoming the limitations of compact
    local language models.}
    Future work will investigate cross-model knowledge
    transfer strategies, in which a high-capacity language
    model guides the evolutionary search to discover
    classification instructions and demonstration subsets
    that are subsequently deployed on smaller local models
    for low-cost inference. The integration of structured
    reasoning steps or symbolic verification mechanisms
    into the evolved instructions will also be explored
    to improve numerical reasoning capabilities.

    \item \textbf{Algorithmic enhancements to evolutionary
    search and demonstration selection.}
    Future extensions will explore dynamic, instance-aware
    demonstration selection mechanisms, allowing the
    few-shot examples provided to the language model to
    adapt to each query instance. Furthermore, the use of
    multi-objective evolutionary optimization will be
    investigated as an alternative to scalar fitness
    regularization, enabling the explicit optimization of
    potentially conflicting criteria such as predictive
    accuracy, demonstration cardinality, prompt length,
    and computational cost. The incorporation of error-driven
    reflection operators may also contribute to improving
    the effectiveness of the evolutionary search.

    \item \textbf{Extension to regression problems.}
    A further research direction is the adaptation of the
    proposed evolutionary framework to tabular regression
    tasks. This extension involves reformulating the
    classification instructions as numerical prediction
    instructions, adapting the response validation and
    recovery mechanisms to continuous outputs, and defining
    fitness functions based on appropriate regression
    performance metrics. This would extend the applicability
    of the proposed framework beyond classification and
    contribute towards the development of a more general
    evolutionary learning methodology based on large
    language models and in-context learning.

\end{itemize}

\section*{Abbreviations}
\begin{description}
  \item[ACC] Classification Accuracy
  \item[APO] Automatic Prompt Optimization
  \item[BBR] Bounded Batch Retry
  \item[CV] Cross-Validation
  \item[DT] Decision Tree
  \item[EC] Evolutionary Computation
  \item[ES] Exemplar Selection
  \item[GA] Genetic Algorithm
  \item[ICL] In-Context Learning
  \item[IO] Instruction Optimization
  \item[kNN] $k$-Nearest Neighbors
  \item[LLM] Large Language Model
  \item[LR] Logistic Regression
  \item[MLP] Multilayer Perceptron
  \item[RBS] Recursive Batch Splitting
  \item[RF] Random Forest
  \item[SVM] Support Vector Machine
  \item[XGB] XGBoost
\end{description}

%Bibliography
\bibliographystyle{unsrt}  
\bibliography{references}
\end{document}